\documentclass[letterpaper]{article}
\usepackage[preprint]{aaai2027}
\usepackage[hyphens]{url}
\usepackage{graphicx}
\usepackage{natbib}
\usepackage{caption}
\definecolor{ICLRBlue}{RGB}{0,153,204}

\usepackage{amsmath,amssymb,mathtools}
\usepackage{algorithm}
\usepackage[noend]{algpseudocode}
\usepackage{booktabs}
\usepackage{multirow}
\usepackage{tabularx}
\usepackage{array}
\usepackage{colortbl}
\usepackage{textcomp}
\usepackage{makecell}
\usepackage{xspace}

\newcolumntype{Y}{>{\centering\arraybackslash}X}
\newcolumntype{L}[1]{>{\raggedright\arraybackslash}p{#1}}

\definecolor{CadetBlue}{RGB}{95,158,160}
\definecolor{BlueGreen}{RGB}{0,149,182}
\definecolor{RedOrange}{RGB}{255,83,73}
\definecolor{RevisionBlue}{RGB}{0,0,0}

\newif\ifshowrevisions
\showrevisionsfalse
\newcommand{\rev}[1]{\ifshowrevisions\textcolor{RevisionBlue}{#1}\else#1\fi}

\newcommand{\newadd}[1]{#1}

\definecolor{zebragrey}{rgb}{0.95,0.95,0.95} %

\definecolor{GroupGray}{gray}{0.94}

\definecolor{PhaseGrayBand}{HTML}{F3F3F3}
\definecolor{PhaseGrayText}{HTML}{000000}
\definecolor{PhaseMetaText}{HTML}{616161}

\algrenewcommand\alglinenumber[1]{%
  \footnotesize\color{black!60}#1:}
\algrenewcommand\algorithmicrequire{\textbf{Input:}}
\algrenewcommand\algorithmicensure{\textbf{Output:}}
\newcommand{\PhaseHeader}[2]{%
  \Statex \strut
  \Statex \colorbox{PhaseGrayBand}{%
    \parbox{\dimexpr\linewidth-2\fboxsep\relax}{%
      \color{PhaseGrayText}\bfseries\textsc{#1}%
      \hfill\color{PhaseMetaText}\normalfont\itshape #2}}%
}

\definecolor{TablePanel}{gray}{0.94}
\definecolor{TableMuted}{gray}{0.38}
\newcommand{\tabbest}[1]{\textbf{#1}}
\newcommand{\tabsecond}[1]{\underline{#1}}

\newcommand{\LAYERaPick}{23.14}
\newcommand{\LAYERaHPS}{13.21}
\newcommand{\LAYERaAes}{6.23}
\newcommand{\LAYERaImg}{1.28}
\newcommand{\LAYERaAcc}{0.72}
\newcommand{\LAYERbPick}{22.97}
\newcommand{\LAYERbHPS}{13.08}
\newcommand{\LAYERbAes}{6.27}
\newcommand{\LAYERbImg}{1.24}
\newcommand{\LAYERbAcc}{0.72}
\newcommand{\LAYERcPick}{22.95}
\newcommand{\LAYERcHPS}{12.81}
\newcommand{\LAYERcAes}{6.50}
\newcommand{\LAYERcImg}{1.26}
\newcommand{\LAYERcAcc}{0.71}
\newcommand{\ENCfullAcc}{0.7182}
\newcommand{\ENCnoLAcc}{0.6944}
\newcommand{\ENCnoGAcc}{0.6875}
\newcommand{\ENCnoTAcc}{0.6509}
\newcommand{\CKAlg}{0.61}
\newcommand{\CKAlt}{0.24}
\newcommand{\CKAgt}{0.21}
\newcommand{\CKAmean}{0.35}

\definecolor{RuleGray}{HTML}{AEB8C2}
\definecolor{HeatLight}{HTML}{FBEDEA}
\definecolor{HeatMedium}{HTML}{F4D2C9}
\definecolor{HeatStrong}{HTML}{E8AA9A}
\colorlet{SectionShade}{black!6}

\newcommand{\metricup}{$\uparrow$}
\newcommand{\metricdown}{$\downarrow$}
\DeclareRobustCommand{\heatkey}[2]{%
  \begingroup
  \setlength{\fboxsep}{0.75pt}%
  \setlength{\fboxrule}{0.22pt}%
  \raisebox{-0.12ex}{%
    \fcolorbox{RuleGray}{#1}{\strut #2}}%
  \endgroup}

\newcommand{\FullBridgeLOne}{0.063766}
\newcommand{\FullBridgePSNR}{26.8605}
\newcommand{\FullBridgeSSIM}{0.877930}
\newcommand{\FullBridgeFID}{10.2824}
\newcommand{\FullBridgeAes}{6.23}
\newcommand{\FullBridgeHPS}{8.97}
\newcommand{\FullBridgePick}{20.78}
\newcommand{\FullBridgeIReward}{1.04}

\newcommand{\WithoutReverseLOneHeatCell}{%
  \cellcolor{HeatMedium}\textbf{0.071895}}
\newcommand{\WithoutReversePSNRHeatCell}{%
  \cellcolor{HeatLight}{25.7044}}
\newcommand{\WithoutReverseSSIMHeatCell}{%
  \cellcolor{HeatLight}{0.846408}}
\newcommand{\WithoutReverseFIDHeatCell}{%
  \cellcolor{HeatStrong}\textbf{13.5415}}
\newcommand{\WithoutReverseAesHeatCell}{%
  \cellcolor{HeatLight}{5.88}}
\newcommand{\WithoutReverseHPSHeatCell}{%
  \cellcolor{HeatLight}{8.31}}
\newcommand{\WithoutReversePickHeatCell}{20.42}
\newcommand{\WithoutReverseIRewardHeatCell}{%
  \cellcolor{HeatMedium}\textbf{0.89}}

\newcommand{\WithoutFFTLOneHeatCell}{%
  \cellcolor{HeatLight}{0.068814}}
\newcommand{\WithoutFFTPSNRHeatCell}{%
  \cellcolor{HeatLight}{26.2599}}
\newcommand{\WithoutFFTSSIMHeatCell}{0.860681}
\newcommand{\WithoutFFTFIDHeatCell}{%
  \cellcolor{HeatStrong}\textbf{12.6386}}
\newcommand{\WithoutFFTAesHeatCell}{%
  \cellcolor{HeatLight}{6.09}}
\newcommand{\WithoutFFTHPSHeatCell}{%
  \cellcolor{HeatLight}{8.68}}
\newcommand{\WithoutFFTPickHeatCell}{20.61}
\newcommand{\WithoutFFTIRewardHeatCell}{%
  \cellcolor{HeatLight}{0.98}}

\newcommand{\WithoutEMALOneHeatCell}{%
  \cellcolor{HeatLight}{0.065826}}
\newcommand{\WithoutEMAPSNRHeatCell}{26.7405}
\newcommand{\WithoutEMASSIMHeatCell}{0.873218}
\newcommand{\WithoutEMAFIDHeatCell}{%
  \cellcolor{HeatLight}{10.5478}}
\newcommand{\WithoutEMAAesHeatCell}{6.17}
\newcommand{\WithoutEMAHPSHeatCell}{8.82}
\newcommand{\WithoutEMAPickHeatCell}{20.69}
\newcommand{\WithoutEMAIRewardHeatCell}{%
  \cellcolor{HeatLight}{1.01}}

\definecolor{CadetBlue}{RGB}{95,158,160}
\definecolor{BlueGreen}{RGB}{0,149,182}
\definecolor{RedOrange}{RGB}{255,83,73}
\definecolor{RevisionBlue}{RGB}{0,82,155}
\definecolor{zebragrey}{rgb}{0.95,0.95,0.95}
\definecolor{HeaderBG}{HTML}{F0EDF5}
\definecolor{DeltaUpColor}{RGB}{255,83,73}
\definecolor{DeltaDownColor}{RGB}{0,149,182}
\definecolor{BestDeltaUpColor}{RGB}{184,47,40}
\definecolor{BestDeltaDownColor}{RGB}{0,102,123}
\definecolor{SecondDeltaUpColor}{RGB}{218,66,57}
\definecolor{SecondDeltaDownColor}{RGB}{0,124,149}
\definecolor{BestCellBG}{HTML}{CFE2FF}
\definecolor{SecondCellBG}{HTML}{E8F1FF}

\newcommand{\DeltaUpTone}{DeltaUpColor}
\newcommand{\DeltaDownTone}{DeltaDownColor}
\newcommand{\DeltaUp}[1]{%
\textcolor{\DeltaUpTone}{\textuparrow #1}}
\newcommand{\DeltaDown}[1]{%
\textcolor{\DeltaDownTone}{\textdownarrow #1}}

\newcommand{\MetricValue}[2]{%
\mbox{#1%
  \if\relax\detokenize{#2}\relax
  \else
    \kern0.1pt%
    \raisebox{-0.65ex}{%
      \fontsize{5.0}{5.2}\selectfont #2}%
  \fi}%
}

\newcommand{\UnderlineValue}[1]{\underline{#1}}
\newcommand{\BaseModel}[1]{%
\rotatebox[origin=c]{90}{\textbf{#1}}%
}

\DeclareRobustCommand{\LegendUpArrow}{%
\textcolor{DeltaUpColor}{\textuparrow}%
}
\DeclareRobustCommand{\LegendDownArrow}{%
\textcolor{DeltaDownColor}{\textdownarrow}%
}
\DeclareRobustCommand{\LegendBest}{%
\begingroup
\setlength{\fboxsep}{0.7pt}%
\colorbox{BestCellBG}{\strut best}%
\endgroup%
}
\DeclareRobustCommand{\LegendSecond}{%
\begingroup
\setlength{\fboxsep}{0.7pt}%
\colorbox{SecondCellBG}{\strut second best}%
\endgroup%
}

\newcommand{\BestCell}[1]{%
\cellcolor{BestCellBG}%
\begingroup
\renewcommand{\DeltaUpTone}{BestDeltaUpColor}%
\renewcommand{\DeltaDownTone}{BestDeltaDownColor}%
#1%
\endgroup%
}

\newcommand{\SecondCell}[1]{%
\cellcolor{SecondCellBG}%
\begingroup
\renewcommand{\DeltaUpTone}{SecondDeltaUpColor}%
\renewcommand{\DeltaDownTone}{SecondDeltaDownColor}%
#1%
\endgroup%
}

\DeclareRobustCommand{\LegendUpArrow}{%
\textcolor{DeltaUpColor}{\textuparrow}}

\DeclareRobustCommand{\LegendDownArrow}{%
\textcolor{DeltaDownColor}{\textdownarrow}}

\DeclareRobustCommand{\LegendBest}{%
\begingroup
\setlength{\fboxsep}{0.7pt}%
\colorbox{BestCellBG}{\strut best}%
\endgroup}

\DeclareRobustCommand{\LegendSecond}{%
\begingroup
\setlength{\fboxsep}{0.7pt}%
\colorbox{SecondCellBG}{\strut second best}%
\endgroup}

\newcommand{\TableDataRow}[6]{%
#1 & {\fontsize{9}{10.2}\selectfont\mbox{#2}} &
#3 & #4 & #5 & #6 \\%
}

\newcolumntype{B}{>{\centering\arraybackslash}m{9pt}}
\newcolumntype{V}{>{\centering\arraybackslash}X}

\newcolumntype{M}{%
>{\raggedright\arraybackslash}m{69pt}}

\begin{document}

\title{Reusable Latent Reward Interfaces for Diffusion Alignment}

\author{
Yuwei Zhang\textsuperscript{\rm 1}\equalcontrib,
Chubin Chen\textsuperscript{\rm 2}\equalcontrib,
Hao Chen\textsuperscript{\rm 2}\equalcontrib,
Zongyan Zhang\textsuperscript{\rm 3}\corresponding,
and Yonggang Qi\textsuperscript{\rm 1}\corresponding
}

\affiliations{
\textsuperscript{\rm 1}Beijing University of Posts and Telecommunications, Beijing, China\\
\textsuperscript{\rm 2}Tsinghua University, Beijing, China\\
\textsuperscript{\rm 3}Peking University, Beijing, China
}

\maketitle

\begin{abstract}
Reward-based alignment has become a key technique for improving diffusion and flow models. Existing reward models, however, operate on decoded images and recent latent reward models remain tightly coupled to specific generators, requiring repeated large-scale preference training for each diffusion architecture. Consequently, latent reward evaluation has yet to become a reusable infrastructure for alignment. In this work, we target a reusable latent reward interface consisting of \textsc{Latent Critic} and \textsc{Latent Bridge}. \textsc{Latent Critic} predicts human preference directly from noisy diffusion latents using features extracted from a pretrained diffusion backbone, enabling decoding-free reward evaluation at arbitrary noise levels with a single forward pass. \textsc{Latent Bridge} further aligns heterogeneous latent spaces to a shared canonical representation without additional preference annotations or retraining of the critic. Together, they amortize the cost of latent reward modeling across both architectures and alignment pipelines, replacing repeated large-scale preference training with inexpensive annotation-free latent adaptation. Experiments on multiple diffusion backbones demonstrate that the proposed framework enables a single frozen critic to be reused across heterogeneous generators for both post-training and inference-time alignment, while achieving up to $1.36\times$ faster post-training and $1.77\times$ faster inference without sacrificing alignment quality. Project page is available at \textcolor{ICLRBlue}{\url{https://yuwei-frank.github.io/latent-reward/}}.
\end{abstract}

\section{Introduction}
\label{sec:intro}

Diffusion and flow models have become the dominant paradigm for high-quality visual synthesis. Large-scale pre-training, however, optimizes a likelihood objective over web-scale data rather than human preference, and the resulting models often fall short in aesthetic quality, semantic faithfulness, and instruction following. Reward-based alignment has emerged as the standard remedy: a reward model encodes human preference as a scalar signal, and the generator is steered toward high-reward regions of its output distribution. Alignment is now a routine stage of the modern generative pipeline, and the reward model rather than the generator alone increasingly determines the quality of the final output.

Existing alignment methods fall into two regimes. \emph{Post-training parameter optimization} updates the generator weights against a reward signal, through policy-gradient reinforcement learning~\cite{black2024trainingdiffusionmodelsreinforcement,fan2023dpokreinforcementlearningfinetuning}, direct preference objectives~\cite{wallace2023diffusionmodelalignmentusing,yang2024usinghumanfeedbackfinetune}, differentiable reward back-propagation~\cite{clark2024directlyfinetuningdiffusionmodels}, or recent flow-native formulations~\cite{zheng2026diffusionnftonlinediffusionreinforcement,liu2025flowgrpotrainingflowmatching}. \emph{Inference-time trajectory optimization} instead keeps the weights frozen and steers the sampling process, via reward guidance~\cite{chung2023diffusionposteriorsamplinggeneral,bansal2023universalguidancediffusionmodels}, sequential Monte Carlo and particle steering~\cite{singhal2025generalframeworkinferencetimescaling,li2024derivativefreeguidancecontinuousdiscrete}, or Best-of-$N$ selection and search over denoising paths~\cite{ma2025inferencetimescalingdiffusionmodels}. The two regimes differ in cost profile and flexibility, but they share a common requirement: both must repeatedly assess how promising an intermediate noisy latent $\mathbf{z}_t$ is, i.e., for credit assignment across denoising steps in the former, and for reweighting or selecting trajectories in the latter.

Prevailing reward models cannot answer this query directly, because they are defined on decoded images at the endpoint of the trajectory. Consequently, they cannot directly assess intermediate noisy latent states, and reward feedback remains delayed until the generation process is complete. Moreover, evaluating an intermediate state requires completing the remaining denoising process followed by VAE decoding, introducing substantial computational overhead for repeated reward queries. As a result, existing reward interfaces remain fundamentally anchored at the trajectory endpoint, limiting their effectiveness for intermediate-state evaluation and optimization.

A cleaner alternative is to define the reward directly on noisy latents. Such a model enables direct evaluation of intermediate states with a single forward pass, eliminating the need for repeated denoising and VAE decoding, and once trained, it can serve both alignment regimes. Yet few works pursue this route, and existing ones remain narrowly scoped, due to unsustainable training cost. A latent reward model that rivals foundation-scale pixel-space reward models~\cite{xu2023imagerewardlearningevaluatinghuman,kirstain2023pickapicopendatasetuser,wu2023humanpreferencescorev2,ma2025hpsv3widespectrumhumanpreference} must be trained with comparable preference data and compute. Critically, this cost is not paid once. A latent reward model is bound to the latent space of a particular VAE and the noise schedule of a particular generator, so each new backbone and each improved reward definition requires repeating the large-scale training. The total cost scales with the product of generators and reward definitions rather than their sum, which is untenable given how rapidly both evolve. Existing works consequently train at much smaller scales, trading away accuracy and generality \cite{zhang2025diffusionmodelnoiseawarelatent,liu2026vlmbasedrewardsdiffusionnativelatent}.

In this work, we ask: \emph{Can latent reward evaluation be made reusable across heterogeneous diffusion architectures and alignment pipelines without repeated large-scale preference training?} We answer this question with \textsc{Latent Critic} and \textsc{Latent Bridge}, which together transform latent reward evaluation from a generator-specific model into a reusable reward interface.

\textsc{Latent Critic} is a lightweight latent reward model that predicts human preference directly from noisy diffusion latents. Built upon a pretrained diffusion backbone with lightweight projection and noise-level calibration modules, it learns from human preference pairs, enabling decoding-free reward evaluation at arbitrary noise levels with a single forward pass. Once trained, the same critic can be queried consistently throughout the generation trajectory, making it directly applicable to both post-training parameter optimization and inference-time trajectory optimization.

To make the critic reusable across heterogeneous latent spaces, we further introduce \textsc{Latent Bridge}, a lightweight latent adaptation module that projects model-specific latent representations into a shared canonical latent space. Rather than learning preference again for every generator, the bridge is trained solely from paired latent representations produced by two VAEs, requiring neither additional preference annotations nor any retraining of the critic. Consequently, adapting the reward interface to a new diffusion backbone no longer requires another round of large-scale preference learning, but only an inexpensive annotation-free latent adaptation.

Together, \textsc{Latent Critic} and \textsc{Latent Bridge} amortize the cost of latent reward modeling across both architectures and alignment paradigms. Instead of training a separate latent reward model for every combination of generator and reward definition, our framework maintains one frozen critic shared across heterogeneous generators and optimization pipelines, with only a lightweight bridge required for each new latent space. This turns latent reward evaluation into a reusable infrastructure for diffusion alignment rather than a generator-specific component.

We evaluate the proposed framework on multiple generators, including SD3.5M, FLUX, Z-Image, and SDXL. Integrated with DiffusionNFT for post-training alignment, \textsc{Latent Critic} achieves a $\mathbf{1.36\times}$ training speedup and substantially reduces GPU memory usage while improving generation quality under multiple evaluation metrics. For Best-of-$N$ inference, it delivers $\mathbf{1.44\times}$ and $\mathbf{1.77\times}$ speedups over the Aesthetic and HPSv3 reward models, respectively, while maintaining strong preference classification accuracy across noise levels. With \textsc{Latent Bridge}, the same frozen critic transfers across heterogeneous generators without any additional preference supervision.

\section{Related Work}
\label{sec:related}
\subsection{Reward Modeling for Diffusion Alignment}

Reward models are central to aligning diffusion and flow models with human preferences. Most existing methods evaluate generated images directly in pixel space using learned preference models, such as ImageReward~\cite{xu2023imagerewardlearningevaluatinghuman}, HPSv3~\cite{ma2025hpsv3widespectrumhumanpreference}, and PickScore~\cite{kirstain2023pickapicopendatasetuser}. While effective, these reward models are inherently defined on decoded images, requiring complete denoising and VAE decoding before preference can be evaluated.

To overcome this limitation, recent studies have explored latent-space reward modeling by predicting preference directly from latent representations or intermediate diffusion states~\cite{jia2025rewardfinetuningtwostepdiffusion,ding2024dollarfewstepvideogeneration,mi2026videogenerationmodelsgood,zhong2026euphoniumsteeringvideoflow,yuan2026inferencetimephysicsalignmentvideo,zhang2025diffusionmodelnoiseawarelatent,liu2026vlmbasedrewardsdiffusionnativelatent,xian2026consistentnoisylatentrewards,yang2026ditreward,wu2026prism,go2026stitchedvaluemodel}. Although this direction brings reward evaluation closer to the flow process, existing methods are generally designed for specific generators or latent spaces, making them difficult to reuse across heterogeneous diffusion architectures. In contrast, our framework combines a flow-native latent critic with a lightweight latent canonicalization module, enabling transferable latent reward modeling through a shared canonical latent space.

\subsection{Reward-Based Post-Training and Inference-Time Alignment}

Reward models have been used under two complementary alignment paradigms. Post-training alignment improves the generator through reinforcement learning or preference optimization~\cite{zheng2026diffusionnftonlinediffusionreinforcement,yue2026knowstepfasterbetter,lee2026pcpoproportionatecreditpolicy,liu2025flowgrpotrainingflowmatching,xue2025dancegrpounleashinggrpovisual,li2025branchgrpostableefficientgrpo}, whereas inference-time alignment improves individual generation trajectories through additional computation, such as trajectory search, candidate selection, or reward-guided optimization~\cite{kim2025inferencetimescalingflowmodels,zhang2025inferencetimescalingdiffusionmodels,singhal2025generalframeworkinferencetimescaling,he2025scalingimagevideogeneration,ramesh2025testtimescalingdiffusionmodels,jain2025diffusiontreesamplingscalable,kim2025testtimealignmentdiffusionmodels}.

Despite relying on closely related preference signals, these two paradigms are typically studied in isolation. Existing methods generally design and evaluate their reward mechanisms for either parameter optimization during post-training or trajectory optimization during inference~\cite{xian2026consistentnoisylatentrewards,li2026objectiveawareprocess,wu2025densedpofinegrainedtemporalpreference,shen2025directlyaligningdiffusiontrajectory,yu2025ttsnaptesttimescalingdiffusion,wu2026prism,zhao2026latsearch,go2026stitchedvaluemodel}, rather than examining whether the same reward interface can support both settings. Consequently, it remains underexplored whether a single critic can provide consistent feedback across optimization stages, from updating model parameters during training to evaluating and refining intermediate trajectories at inference time.
Our framework bridges these two settings with a reusable flow-native reward interface, enabling the same frozen \textsc{Latent Critic} to support both post-training and inference-time alignment.

\section{Method}
\label{sec:method}

\begin{figure*}[t]
    \centering
    \includegraphics[width=0.98\textwidth]{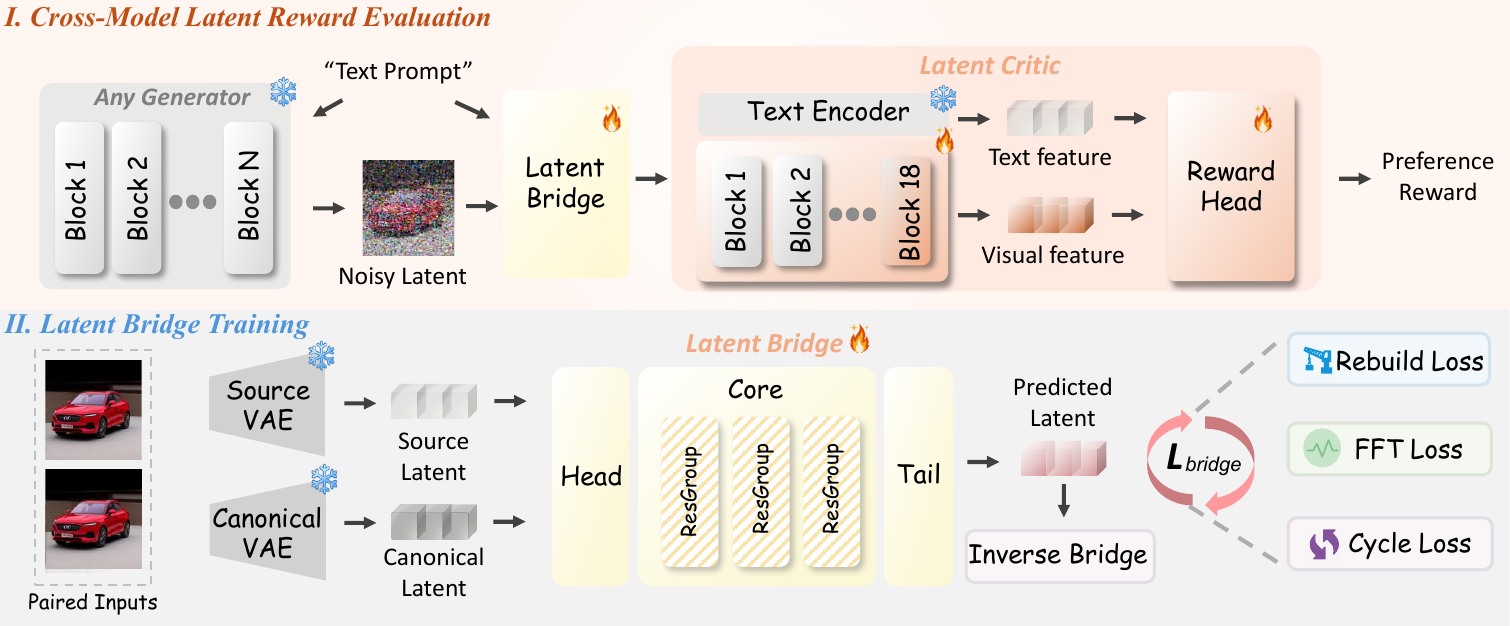}
  \caption{
\textbf{Overview of our reusable cross-model latent reward framework.}
\textit{Top: Cross-model latent reward evaluation.}
A noisy latent produced by an arbitrary generator is mapped into the canonical latent space by the Latent Bridge and then evaluated by the Latent Critic, which combines text and visual features to predict a decoding-free preference reward.
\textit{Bottom: Latent Bridge training.}
Paired inputs are encoded by the source and canonical VAEs, and the bridge is trained to align their latent representations using reconstruction, FFT, and cycle-consistency losses.
Snowflake and flame icons denote frozen and trainable modules, respectively.
}

    \label{fig:teaser}
\end{figure*}

In this section, we first formulate flow-native preference evaluation over noisy latent states, then introduce \textsc{Latent Critic} and its training objective. 
We further present \textsc{Latent Bridge} for cross-VAE canonicalization and describe how the same frozen critic supports both post-training and inference-time alignment. The overall framework is illustrated in Fig.~\ref{fig:teaser}.

\subsection{Flow-Native Preference Formulation}
\label{subsec:flow_pref}

To extend preference evaluation from the final decoded output to the flow trajectory, we formulate it directly over noisy latent states at different noise levels. We use the latent space of Diffusion Transformer (DiT) as the canonical space $\mathcal{Z}_{\mathrm{can}}$, with VAE encoder $E_{\mathrm{can}}$.

Let $x$ be an image and $c$ its corresponding prompt. We encode $x$ into a clean canonical latent $z_0=E_{\mathrm{can}}(x)$. Under flow matching, we define a noisy latent state as
\begin{equation}
z_{\sigma}
=
(1-\sigma)\,z_0+\sigma\,\epsilon,
\qquad
\epsilon\sim\mathcal{N}(0,I),
\qquad
\sigma\in[0,1),
\label{eq:flow_state}
\end{equation}
where a larger $\sigma$ denotes an earlier and noisier state along the flow trajectory. We uniformly sample $\sigma$ from a discrete noise grid specified in the supplementary material.
Given a preferred image $x^{+}$ and a rejected image $x^{-}$ under the same prompt $c$, we construct their corresponding noisy latents $z_{\sigma}^{+}$ and $z_{\sigma}^{-}$ using Eq.~\eqref{eq:flow_state}. We learn a noise-conditioned critic $r_{\psi}(z,c,\sigma)\in\mathbb{R}$ such that the latent derived from the preferred image receives a higher score at the same noise level. We model pairwise preference as
\begin{equation}
\begin{aligned}
\mathbb{P}\!\left(x^{+}\succ x^{-}\mid c,\sigma\right)
&=
\operatorname{sigmoid}\!\big(\Delta r\big),\\
\Delta r
&=
r_{\psi}(z_{\sigma}^{+},c,\sigma)
-
r_{\psi}(z_{\sigma}^{-},c,\sigma).
\end{aligned}
\label{eq:pref_likelihood}
\end{equation}

\subsection{Calibrated Latent Preference Scoring}
\label{subsec:critic}

To enable direct preference evaluation of intermediate flow states without repeated VAE decoding, the critic must operate on noisy latents while remaining lightweight enough for frequent reward queries. We therefore reuse the pretrained DiT backbone and its text encoders, with lightweight projection and calibration modules for preference learning. 

Specifically, we parameterize the critic through a shared text--visual embedding space, turning preference scoring into calibrated semantic alignment in latent space. We construct a text anchor by fusing tri-encoder representations and projecting them into a $d$-dimensional space:
\begin{equation}
t(c)
=
W_t \,
\operatorname{concat}\!\big(
e_{\mathrm{L}}(c),
e_{\mathrm{G}}(c),
e_{\mathrm{T5}}(c)
\big)
\in \mathbb{R}^{d},
\label{eq:text_anchor}
\end{equation}
where $e_{\mathrm{L}}$ and $e_{\mathrm{G}}$ are pooled CLIP-L and CLIP-G features, and $e_{\mathrm{T5}}$ is the terminal-token representation from T5-XXL. We directly reuse these frozen text encoders from DiT rather than introducing separately trained reward branches~\cite{esser2024scalingrectifiedflowtransformers}. The CLIP encoders provide overlapping but non-redundant visual--semantic evidence, whereas T5 contributes distinct linguistic context for complex, detailed, long prompts and typography. Tab.~\ref{tab:ablation_rl_layer}(b) analyzes the contribution of the three encoders.

For a noisy state $z_{\sigma}$, we extract text- and noise-conditioned features from the DiT backbone. Let $H_{L}(z_{\sigma},c,\sigma)$ denote the hidden states at layer $L$. We summarize them with a permutation-invariant operator $\rho$ and project the resulting feature into the same space:
\begin{equation}
v(z_{\sigma},c,\sigma)
=
W_v \,\rho\!\left(H_{L}(z_{\sigma},c,\sigma)\right)
\in \mathbb{R}^{d}.
\label{eq:visual_embed}
\end{equation}
We define the critic as a calibrated cosine similarity:
\begin{equation}
\begin{aligned}
r_{\psi}(z_{\sigma},c,\sigma)
&=\gamma\,
\frac{\langle t(c),v(z_{\sigma},c,\sigma)\rangle}
{\|t(c)\|_2\|v(z_{\sigma},c,\sigma)\|_2},\\
\gamma&=\exp(\omega_{\mathrm{align}}).
\end{aligned}
\label{eq:critic_def}
\end{equation}
where the learnable positive scalar $\gamma$ calibrates the scale of the pairwise preference logits. We keep $E_{\mathrm{can}}$ and all three text encoders frozen, and optimize the DiT feature extractor, projection heads $W_t$ and $W_v$, and calibration parameter $\omega_{\mathrm{align}}$. The exact construction of $e_{\mathrm{L}}$, $e_{\mathrm{G}}$, and $e_{\mathrm{T5}}$, the choice of layer $L$ and aggregation operator $\rho$, and all optimization details are specified in the supplementary material.

\subsection{Learning from Curated Noisy-State Preferences}
\label{subsec:training}

To learn reliable preference signals across the flow trajectory, we construct curated noisy-state preference pairs and optimize the critic with a noise-conditioned pairwise objective.

We train \textsc{Latent Critic} on HPDv3, a large-scale collection of human-annotated preference pairs. Following~\cite{zhang2025diffusionmodelnoiseawarelatent}, we apply multi-model heuristic filtering to retain pairs with reliable auxiliary preference signals. We further discard pairs with tied human vote distributions, yielding strictly binary supervision. The effect of preference-pair filtering is evaluated in the supplementary material.

For each preference pair $(x^{+},x^{-},c)$, we encode both images using the canonical encoder $E_{\mathrm{can}}$ to obtain $z_0^{+}$ and $z_0^{-}$. We then sample $\sigma\sim p(\sigma)$ and construct the corresponding noisy latent states using Eq.~\eqref{eq:flow_state}. Sampling across noise levels exposes the critic to different stages of the flow trajectory rather than restricting preference learning to the final denoised output.

Let
\begin{equation}
\Delta r
=
r_{\psi}(z_{\sigma}^{+},c,\sigma)
-
r_{\psi}(z_{\sigma}^{-},c,\sigma).
\end{equation}
In the implementation, all sampled noise levels are weighted equally. We minimize the prompt-frequency-weighted pairwise negative log-likelihood:
\begin{equation}
\begin{aligned}
\mathcal{L}_{\mathrm{pref}}
=
\mathbb{E}_{(x^{+},x^{-},c)\sim\mathcal{D}}
\mathbb{E}_{\sigma\sim p(\sigma)}
\Big[
w(c)\,
\big(
-\log \operatorname{sigmoid}(\Delta r)
\big)
\Big].
\end{aligned}
\label{eq:pref_loss}
\end{equation}

To prevent frequently repeated prompts from dominating training, we apply normalized inverse-frequency weighting:
\begin{equation}
w(c)
=
\frac{
(n(c)+\tau)^{-1}
}{
\mathbb{E}_{c'\sim\mathcal{D}}
\big[
(n(c')+\tau)^{-1}
\big]
},
\label{eq:prompt_weight}
\end{equation}
where $n(c)$ denotes the frequency of prompt $c$ and $\tau>0$ is a smoothing constant. The discretization of $p(\sigma)$, the concrete noise-level grid, and the prompt-frequency smoothing parameter are specified in the supplementary material.

\subsection{Latent Bridge for Cross-VAE Canonicalization}
\label{subsec:bridge}

Diffusion and flow generators differ not only in their denoising backbones but also in their VAEs, which induce heterogeneous latent spaces with incompatible dimensions, statistics, and latent geometries. To reuse the same frozen critic across different architectures, we introduce \textsc{Latent Bridge}, a lightweight cross-VAE canonicalization module that maps source latents into the canonical space used by \textsc{Latent Critic}.

For a source generator with latent space $\mathcal{Z}_{\mathrm{src}}$ and VAE encoder $E_{\mathrm{src}}$, we learn a lightweight canonicalization mapping
$T_\theta:\mathcal{Z}_{\mathrm{src}}\rightarrow\mathcal{Z}_{\mathrm{can}}$.
A noisy source latent is first mapped into the canonical space and then evaluated by the frozen critic:
\begin{equation}
\hat{z}_\sigma
=
T_\theta\!\left(z^{\mathrm{src}}_\sigma\right),
\qquad
\mathrm{score}(z^{\mathrm{src}}_\sigma,c,\sigma)
=
r_\psi(\hat{z}_\sigma,c,\sigma).
\label{eq:bridge_interface}
\end{equation}

We implement $T_\theta$ as a lightweight 12-block, 64-channel fully convolutional network. Its detailed architecture is provided in the supplementary material.

We train $T_\theta$ using paired latents constructed offline by encoding the same image with the source and canonical VAEs:
\begin{equation}
(z_{\mathrm{src}},z_{\mathrm{can}})
=
\big(
E_{\mathrm{src}}(x),
E_{\mathrm{can}}(x)
\big),
(z_{\mathrm{src}},z_{\mathrm{can}})
\sim\mathcal{P}.
\end{equation}
This training process requires neither additional preference annotations nor retraining of the critic.

To preserve the correspondence between the source and canonical latent spaces while avoiding oversmoothing, we jointly optimize $T_\theta$ with an auxiliary inverse mapping
$S_\phi:\mathcal{Z}_{\mathrm{can}}\rightarrow\mathcal{Z}_{\mathrm{src}}$:
\begin{equation}
\min_{\theta,\phi}\;
\mathbb{E}_{(z_{\mathrm{src}},z_{\mathrm{can}})\sim\mathcal{P}}
\Big[
\lambda_{\mathrm{rec}}\,\ell_{\mathrm{rec}}
+
\lambda_{\mathrm{spec}}\,\ell_{\mathrm{spec}}
+
\lambda_{\mathrm{cyc}}\,\ell_{\mathrm{cyc}}
\Big],
\label{eq:bridge_obj}
\end{equation}
where $\ell_{\mathrm{rec}}$, $\ell_{\mathrm{spec}}$, and $\ell_{\mathrm{cyc}}$ denote Charbonnier reconstruction, Fourier-spectrum matching, and cycle-consistency losses, respectively.

We instantiate the three loss terms as follows:
\begin{align}
\ell_{\mathrm{rec}}
&=
\sqrt{
\big\|
T_\theta(z_{\mathrm{src}})
-
z_{\mathrm{can}}
\big\|_2^2
+
\varepsilon^2
},
\label{eq:bridge_rec}\\
\ell_{\mathrm{spec}}
&=
\Big\|
\big|
\operatorname{FFT}
\big(
T_\theta(z_{\mathrm{src}})
\big)
\big|
-
\big|
\operatorname{FFT}(z_{\mathrm{can}})
\big|
\Big\|_1,
\label{eq:bridge_spec}\\
\ell_{\mathrm{cyc}}
&=
\sqrt{
\big\|
S_\phi
\big(
T_\theta(z_{\mathrm{src}})
\big)
-
z_{\mathrm{src}}
\big\|_2^2
+
\varepsilon^2
}.
\label{eq:bridge_cyc}
\end{align}

During downstream alignment, we apply noise in the source latent space to obtain $z^{\mathrm{src}}_\sigma$. The resulting noisy state is mapped into the canonical space by $T_\theta$ and evaluated by the critic at the corresponding noise level $\sigma$. Additional architectural, optimization, and stabilization details are provided in the supplementary material.

\subsection{Reusable Preference Interface}
\label{subsec:interface}

To reuse the same critic across alignment regimes and model architectures, we formulate a common flow-native preference interface over intermediate latent states. After training, the frozen \textsc{Latent Critic} evaluates a source latent through
\begin{equation}
\mathcal{R}\!\left(z^{\mathrm{src}}_{\sigma},c,\sigma\right)
\;\triangleq\;
r_{\psi}\!\left(
T_{\theta}\!\left(z^{\mathrm{src}}_{\sigma}\right),
c,
\sigma
\right),
\label{eq:pref_interface}
\end{equation}
where $T_{\theta}$ denotes the trained \textsc{Latent Bridge} for a non-canonical generator and reduces to the identity mapping for the canonical model.

The same frozen critic supports both post-training parameter optimization and inference-time trajectory optimization. During post-training, $\mathcal{R}$ provides reward feedback for updating generator parameters. During inference, it evaluates intermediate candidate trajectories for selection or refinement while keeping the generator fixed. Both settings therefore reuse the same reward interface without requiring separately trained task-specific reward models.

Compared with pixel-space rewards of the form $\mathrm{RM}(\mathrm{Dec}(z))$, Eq.~\eqref{eq:pref_interface} avoids repeated VAE decoding at each reward query. Reward evaluation instead requires only an optional lightweight latent mapping followed by a single critic evaluation, reducing the computational and memory overhead of reward-guided optimization.

The end-to-end procedure, including bridge training, critic training, and canonicalized scoring, is summarized in Algorithm~\ref{alg:overall}.

\begin{table}[!t]
\centering
\begingroup
\fontsize{9}{11.4}\selectfont
\setlength{\tabcolsep}{0.15pt}
\renewcommand{\arraystretch}{1.15}
\begin{tabularx}{\columnwidth}
{@{}B>{\raggedright\arraybackslash}X
*{4}{>{\centering\arraybackslash}m{35pt}}@{}}
\specialrule{\heavyrulewidth}{0pt}{0pt}
\rowcolor{HeaderBG}
\multicolumn{2}{@{}l}{\textbf{Base / Method}} &
{\textbf{Aes.}\textuparrow} &
{\textbf{HPSv3}\textuparrow} &
{\textbf{Pick}\textuparrow} &
{\textbf{ImgR.}\textuparrow} \\
\specialrule{\lightrulewidth}{0pt}{\belowrulesep}
\multicolumn{6}{@{}l}{\textbf{\textit{Post-training Alignment}}} \\
\addlinespace[0.35pt]
\cmidrule(lr){1-6}
\addlinespace[0.2pt]
\TableDataRow{\multirow{4}{*}{\BaseModel{SD3.5M}}}{Baseline}{\MetricValue{5.40}{}}{\MetricValue{9.26}{}}{\MetricValue{22.34}{}}{\MetricValue{0.87}{}}
\cmidrule(lr){2-6}
\TableDataRow{}{DiffNFT (HPSv3)}{\MetricValue{6.06}{\DeltaUp{0.66}}}{\SecondCell{\MetricValue{\UnderlineValue{12.88}}{\DeltaUp{3.62}}}}{\MetricValue{22.36}{\DeltaUp{0.02}}}{\MetricValue{0.94}{\DeltaUp{0.07}}}
\TableDataRow{}{DiffNFT (DiNa-LRM)}{\SecondCell{\MetricValue{\UnderlineValue{6.21}}{\DeltaUp{0.81}}}}{\BestCell{\MetricValue{\textbf{13.21}}{\DeltaUp{3.95}}}}{\SecondCell{\MetricValue{\UnderlineValue{23.09}}{\DeltaUp{0.75}}}}{\SecondCell{\MetricValue{\UnderlineValue{1.19}}{\DeltaUp{0.32}}}}
\TableDataRow{}{\textbf{DiffNFT (\textsc{Ours})}}{\BestCell{\MetricValue{\textbf{6.25}}{\DeltaUp{0.85}}}}{\BestCell{\MetricValue{\textbf{13.21}}{\DeltaUp{3.95}}}}{\BestCell{\MetricValue{\textbf{23.16}}{\DeltaUp{0.82}}}}{\BestCell{\MetricValue{\textbf{1.27}}{\DeltaUp{0.40}}}}
\addlinespace[0.7pt]
\cmidrule(lr){1-6}
\addlinespace[0.2pt]
\TableDataRow{\multirow{3}{*}{\BaseModel{Z-Image}}}{Baseline}{\MetricValue{4.77}{}}{\MetricValue{7.23}{}}{\MetricValue{20.40}{}}{\MetricValue{0.41}{}}
\cmidrule(lr){2-6}
\TableDataRow{}{DiffNFT (HPSv3)}{\SecondCell{\MetricValue{\UnderlineValue{5.74}}{\DeltaUp{0.97}}}}{\SecondCell{\MetricValue{\UnderlineValue{12.78}}{\DeltaUp{5.55}}}}{\SecondCell{\MetricValue{\UnderlineValue{21.71}}{\DeltaUp{1.31}}}}{\SecondCell{\MetricValue{\UnderlineValue{0.99}}{\DeltaUp{0.58}}}}
\TableDataRow{}{\textbf{DiffNFT (\textsc{Ours})}}{\BestCell{\MetricValue{\textbf{6.01}}{\DeltaUp{1.24}}}}{\BestCell{\MetricValue{\textbf{12.97}}{\DeltaUp{5.74}}}}{\BestCell{\MetricValue{\textbf{23.00}}{\DeltaUp{2.60}}}}{\BestCell{\MetricValue{\textbf{1.17}}{\DeltaUp{0.76}}}}
\midrule
\multicolumn{6}{@{}l}{\textbf{\textit{Test-time Alignment}}} \\
\addlinespace[0.35pt]
\cmidrule(lr){1-6}
\addlinespace[0.2pt]
\TableDataRow{\multirow{9}{*}{\BaseModel{SD3.5M}}}{Baseline}{\MetricValue{6.15}{}}{\MetricValue{8.99}{}}{\MetricValue{21.33}{}}{\MetricValue{0.95}{}}
\cmidrule(lr){2-6}
\TableDataRow{}{BoN (Aesthetic)}{\BestCell{\MetricValue{\textbf{6.49}}{\DeltaUp{0.34}}}}{\MetricValue{9.95}{\DeltaUp{0.96}}}{\MetricValue{21.56}{\DeltaUp{0.23}}}{\MetricValue{1.14}{\DeltaUp{0.19}}}
\TableDataRow{}{BoN (HPSv3)}{\MetricValue{6.20}{\DeltaUp{0.05}}}{\BestCell{\MetricValue{\textbf{11.24}}{\DeltaUp{2.25}}}}{\SecondCell{\MetricValue{\UnderlineValue{21.63}}{\DeltaUp{0.30}}}}{\SecondCell{\MetricValue{\UnderlineValue{1.24}}{\DeltaUp{0.29}}}}
\TableDataRow{}{\textbf{BoN (\textsc{Ours})}}{\SecondCell{\MetricValue{\UnderlineValue{6.22}}{\DeltaUp{0.07}}}}{\SecondCell{\MetricValue{\UnderlineValue{10.17}}{\DeltaUp{1.18}}}}{\BestCell{\MetricValue{\textbf{21.64}}{\DeltaUp{0.31}}}}{\BestCell{\MetricValue{\textbf{1.27}}{\DeltaUp{0.32}}}}
\addlinespace[0.35pt]
\cmidrule(lr){2-6}
\TableDataRow{}{RBF (Aesthetic)}{\SecondCell{\MetricValue{\UnderlineValue{6.41}}{\DeltaUp{0.26}}}}{\MetricValue{9.27}{\DeltaUp{0.28}}}{\MetricValue{21.18}{\DeltaDown{0.15}}}{\MetricValue{1.07}{\DeltaUp{0.12}}}
\TableDataRow{}{RBF (HPSv3)}{\MetricValue{6.22}{\DeltaUp{0.07}}}{\SecondCell{\MetricValue{\UnderlineValue{10.81}}{\DeltaUp{1.82}}}}{\MetricValue{21.39}{\DeltaUp{0.06}}}{\MetricValue{1.08}{\DeltaUp{0.13}}}
\TableDataRow{}{RBF (DiNa-LRM)}{\MetricValue{6.27}{\DeltaUp{0.12}}}{\MetricValue{10.10}{\DeltaUp{1.11}}}{\SecondCell{\MetricValue{\UnderlineValue{21.52}}{\DeltaUp{0.19}}}}{\MetricValue{1.13}{\DeltaUp{0.18}}}
\TableDataRow{}{\textbf{RBF (\textsc{Ours})}}{\MetricValue{6.28}{\DeltaUp{0.13}}}{\MetricValue{10.46}{\DeltaUp{1.47}}}{\SecondCell{\MetricValue{\UnderlineValue{21.52}}{\DeltaUp{0.19}}}}{\SecondCell{\MetricValue{\UnderlineValue{1.22}}{\DeltaUp{0.27}}}}
\TableDataRow{}{\textbf{DiffNFT+RBF (\textsc{Ours})}}{\BestCell{\MetricValue{\textbf{6.75}}{\DeltaUp{0.60}}}}{\BestCell{\MetricValue{\textbf{11.37}}{\DeltaUp{2.38}}}}{\BestCell{\MetricValue{\textbf{21.80}}{\DeltaUp{0.47}}}}{\BestCell{\MetricValue{\textbf{1.32}}{\DeltaUp{0.37}}}}
\addlinespace[0.7pt]
\cmidrule(lr){1-6}
\addlinespace[0.2pt]
\TableDataRow{\multirow{5}{*}{\BaseModel{Z-Image}}}{Baseline}{\MetricValue{5.78}{}}{\MetricValue{7.58}{}}{\MetricValue{20.20}{}}{\MetricValue{0.48}{}}
\cmidrule(lr){2-6}
\TableDataRow{}{RBF (Aesthetic)}{\BestCell{\MetricValue{\textbf{6.03}}{\DeltaUp{0.25}}}}{\MetricValue{7.59}{\DeltaUp{0.01}}}{\MetricValue{20.10}{\DeltaDown{0.10}}}{\MetricValue{0.50}{\DeltaUp{0.02}}}
\TableDataRow{}{RBF (HPSv3)}{\MetricValue{5.80}{\DeltaUp{0.02}}}{\BestCell{\MetricValue{\textbf{9.70}}{\DeltaUp{2.12}}}}{\SecondCell{\MetricValue{\UnderlineValue{20.40}}{\DeltaUp{0.20}}}}{\SecondCell{\MetricValue{\UnderlineValue{0.75}}{\DeltaUp{0.27}}}}
\TableDataRow{}{RBF (DiNa-LRM)}{\MetricValue{4.07}{\DeltaDown{1.71}}}{\MetricValue{-5.69}{\DeltaDown{13.27}}}{\MetricValue{0.20}{\DeltaDown{20.00}}}{\MetricValue{-1.40}{\DeltaDown{1.88}}}
\TableDataRow{}{\textbf{RBF (\textsc{Ours})}}{\SecondCell{\MetricValue{\UnderlineValue{5.98}}{\DeltaUp{0.20}}}}{\SecondCell{\MetricValue{\UnderlineValue{9.15}}{\DeltaUp{1.57}}}}{\BestCell{\MetricValue{\textbf{20.60}}{\DeltaUp{0.40}}}}{\BestCell{\MetricValue{\textbf{0.76}}{\DeltaUp{0.28}}}}
\addlinespace[0.7pt]
\cmidrule(lr){1-6}
\addlinespace[0.2pt]
\TableDataRow{\multirow{4}{*}{\BaseModel{FLUX}}}{Baseline}{\MetricValue{6.17}{}}{\MetricValue{8.15}{}}{\MetricValue{20.57}{}}{\MetricValue{0.70}{}}
\cmidrule(lr){2-6}
\TableDataRow{}{RBF (Aesthetic)}{\BestCell{\MetricValue{\textbf{6.45}}{\DeltaUp{0.28}}}}{\MetricValue{8.19}{\DeltaUp{0.04}}}{\MetricValue{20.67}{\DeltaUp{0.10}}}{\MetricValue{0.85}{\DeltaUp{0.15}}}
\TableDataRow{}{RBF (HPSv3)}{\MetricValue{6.06}{\DeltaDown{0.11}}}{\BestCell{\MetricValue{\textbf{10.91}}{\DeltaUp{2.76}}}}{\SecondCell{\MetricValue{\UnderlineValue{20.68}}{\DeltaUp{0.11}}}}{\SecondCell{\MetricValue{\UnderlineValue{0.87}}{\DeltaUp{0.17}}}}
\TableDataRow{}{\textbf{RBF (\textsc{Ours})}}{\SecondCell{\MetricValue{\UnderlineValue{6.23}}{\DeltaUp{0.06}}}}{\SecondCell{\MetricValue{\UnderlineValue{8.97}}{\DeltaUp{0.82}}}}{\BestCell{\MetricValue{\textbf{20.78}}{\DeltaUp{0.21}}}}{\BestCell{\MetricValue{\textbf{1.04}}{\DeltaUp{0.34}}}}
\addlinespace[0.7pt]
\cmidrule(lr){1-6}
\addlinespace[0.2pt]
\TableDataRow{\multirow{3}{*}{\BaseModel{SDXL}}}{Baseline}{\MetricValue{5.59}{}}{\MetricValue{3.74}{}}{\MetricValue{4.99}{}}{\MetricValue{-0.09}{}}
\cmidrule(lr){2-6}
\TableDataRow{}{RBF (HPSv3)}{\SecondCell{\MetricValue{\UnderlineValue{5.71}}{\DeltaUp{0.12}}}}{\BestCell{\MetricValue{\textbf{5.65}}{\DeltaUp{1.91}}}}{\SecondCell{\MetricValue{\UnderlineValue{5.09}}{\DeltaUp{0.10}}}}{\SecondCell{\MetricValue{\UnderlineValue{0.49}}{\DeltaUp{0.58}}}}
\TableDataRow{}{\textbf{RBF (\textsc{Ours})}}{\BestCell{\MetricValue{\textbf{5.80}}{\DeltaUp{0.21}}}}{\SecondCell{\MetricValue{\UnderlineValue{4.98}}{\DeltaUp{1.24}}}}{\BestCell{\MetricValue{\textbf{5.10}}{\DeltaUp{0.11}}}}{\BestCell{\MetricValue{\textbf{0.78}}{\DeltaUp{0.87}}}}
\bottomrule
\end{tabularx}
\endgroup
\caption{\textbf{Post-training alignment and test-time alignment results.}
Aes./Pick/ImgR. abbreviate Aesthetic Score/PickScore/ImageReward.
\LegendUpArrow{}/\LegendDownArrow{} show changes from matched baselines;
\LegendBest{}/\LegendSecond{} mark best/second-best. PickScore is 0--100.}
\label{tab:rl_tts_results}
\end{table}

\section{Experiments}
\label{sec:exp}

 \subsection{Experimental Setup}

  \noindent\textbf{Latent Critic Training.}
  We train the SD3.5M critic~\cite{esser2024scalingrectifiedflowtransformers} on 442,708 HPDv3 pairs~\cite{ma2025hpsv3widespectrumhumanpreference} at $512^2$ for 12K steps, freezing the VAE and text encoders. Training takes 8 hours on 8 GPUs versus HPSv3's reported 48-GPU multi-day budget; evaluation uses $\sigma=0$ and CFG 7.

  \noindent\textbf{Latent Bridge.}
  We align FLUX and Z-Image latents to SD3.5M using 85K non-preference LSDIR images. Center-cropping to $512^2$ and splitting into $256^2$ patches yields $\sim$340K pairs. Each 12-block bridge trains with EMA for 20--50K steps ($\sim$16 minutes on an A800).

  \noindent\textbf{Evaluation Protocol.}
  We report PickScore~\cite{kirstain2023pickapicopendatasetuser}, HPSv3~\cite{ma2025hpsv3widespectrumhumanpreference}, Aesthetic, ImageReward~\cite{xu2023imagerewardlearningevaluatinghuman}, and critic score. Post-training alignment uses 1,000 DrawBench prompts~\cite{saharia2022photorealistic}; test-time alignment uses 200 random ImageReward test prompts. Experiments use 8 A100s; BoN uses $N=10$ and includes the selected sample's final decode. At each $\sigma$, noise tests give latents to latent rewards and decoded noisy images to pixel rewards.

\subsection{Main Results}

\begin{figure}[!t]
    \centering
    \includegraphics[width=\columnwidth]{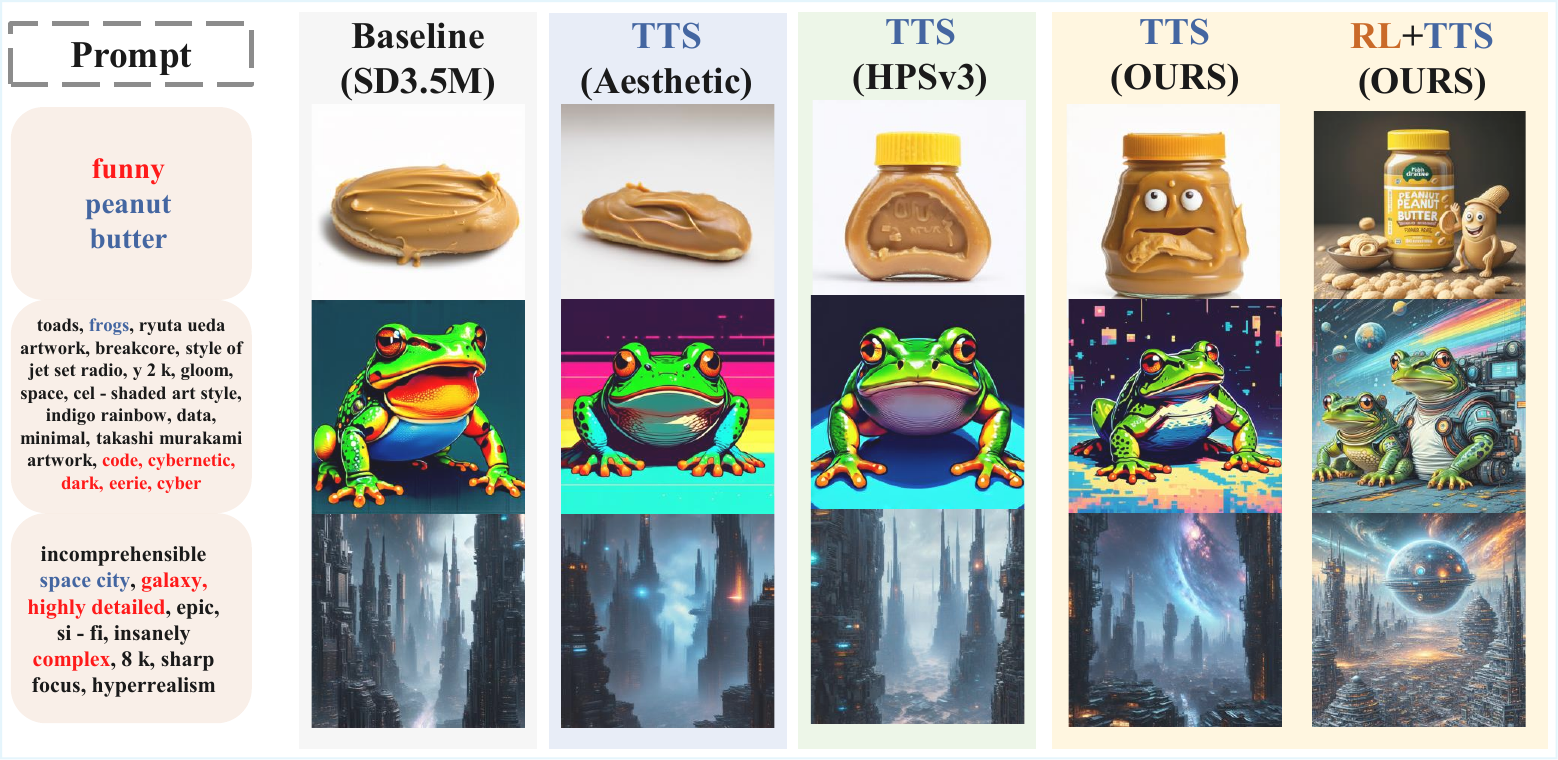}
    \caption{\textbf{Qualitative results.} For each prompt (left), we compare Aesthetic-, HPSv3-, and our reward-guided SD3.5M test-time alignment. Ours improves prompt adherence and reduces artifacts; adding our post-training alignment further improves coherence and detail.}
    \label{main_result}
\end{figure}

\noindent\textbf{Performance in post-training alignment and test-time alignment.}
Tab.~\ref{tab:rl_tts_results} compares pixel- and latent-space rewards in post-training alignment and test-time alignment. With DiffusionNFT~\cite{zheng2026diffusionnftonlinediffusionreinforcement}, ours scores the iteratively denoised clean latent directly, avoiding both decoder overhead and artifacts; the resulting SD3.5M leads on PickScore and ImageReward. In BoN, conventional rewards fully denoise and decode every candidate, whereas ours filters trajectories at $\sigma=0.6$. In RBF~\cite{kim2025inferencetimescalingflowmodels}, it supplies continuous feedback at every step without decoding. The combined DiffNFT+RBF setting further improves all four metrics, showing that the same critic benefits both parameter and trajectory optimization. Bridge-based transfer remains competitive on FLUX and Z-Image despite their heterogeneous latent spaces.Qualitative comparisons are presented in Fig.~\ref{main_result}.

\rev{As in TTSnap~\cite{yu2025ttsnaptesttimescalingdiffusion}, directly optimized in-domain metrics can saturate; a higher HPSv3 score under HPSv3 guidance therefore does not imply uniformly better perceptual quality. Although HPSv3 is $\sim3\times$ larger than our critic, ours leads the central out-of-domain ImageReward comparisons and improves every metric over HPSv3 in Z-Image post-training alignment. Unlike sample-only search, this experiment updates a policy backbone independent of the SD3.5M critic and therefore provides a stronger transfer test.}

\newadd{Against DiNa-LRM, ours is slightly better or comparable in-model, while DiNa-LRM fails cross-model without Latent Bridge. We omit its Z-Image post-training alignment because its direct-transfer test-time alignment already fails, making policy updates with that uncalibrated signal uninformative.}

\begin{algorithm}[!t]
\caption{End-to-end training and canonicalized decoding-free scoring}
\label{alg:overall}
\begin{algorithmic}[1]
\Require \parbox[t]{.90\linewidth}{\raggedright Curated preferences
  $\mathcal{D}=\{(x^+,x^-,c)\}$, pairing images $\mathcal{X}$, and noise
  distribution $p(\sigma)$}
\Require \parbox[t]{.90\linewidth}{\raggedright Encoders
  $E_{\mathrm{src}},E_{\mathrm{can}}$, canonical critic
  $r_\psi(\cdot,c,\sigma)$}
\Ensure \parbox[t]{.90\linewidth}{\raggedright Translator $T_\theta$, inverse $S_\phi$, and
  critic parameters $\psi$}

\PhaseHeader{Train \textsc{Latent Bridge}}{canonical alignment}
\State \parbox[t]{.87\linewidth}{\raggedright Build paired latents
  $\mathcal{P}=\{(E_{\mathrm{src}}(x),E_{\mathrm{can}}(x)):x\in\mathcal{X}\}$}
\For{each bridge step with $(z_{\mathrm{src}},z_{\mathrm{can}})\sim\mathcal{P}$}
    \State $\hat{z}\gets T_\theta(z_{\mathrm{src}})$
    \State $\ell\gets
      \lambda_{\mathrm{rec}}\ell_{\mathrm{rec}}+
      \lambda_{\mathrm{spec}}\ell_{\mathrm{spec}}+
      \lambda_{\mathrm{cyc}}\ell_{\mathrm{cyc}}$
    \State Update $(\theta,\phi)$ by minimizing $\ell$
\EndFor

\PhaseHeader{Train \textsc{Latent Critic}}{canonical space}
\For{each critic step with $(x^+,x^-,c)\sim\mathcal{D}$}
    \State Sample $\sigma\sim p(\sigma)$ and form
    \Statex \hspace{\algorithmicindent}$z_\sigma^\pm\gets
      (1-\sigma)E_{\mathrm{can}}(x^\pm)+\sigma\epsilon^\pm$
    \State $\Delta r\gets
      r_\psi(z_\sigma^+,c,\sigma)-r_\psi(z_\sigma^-,c,\sigma)$
    \State Update $\psi$ by minimizing
    \Statex \hspace{\algorithmicindent}%
      $w(c)\big(-\log\operatorname{sigmoid}(\Delta r)\big)$
\EndFor

\PhaseHeader{Use-time scoring}{any generator}
\State \Return $\mathcal{R}(z^{\mathrm{src}}_\sigma,c,\sigma)
  =r_\psi(T_\theta(z^{\mathrm{src}}_\sigma),c,\sigma)$
\end{algorithmic}
\end{algorithm}

\begin{figure}[!htbp]
    \centering
    \includegraphics[width=\columnwidth]{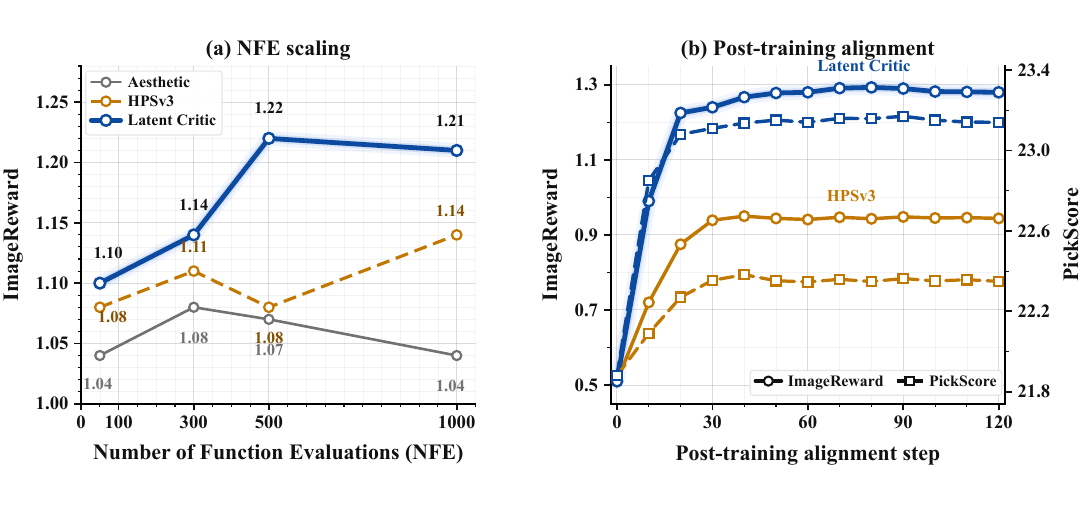}
    \caption{\textbf{Reward analysis.}
    \textbf{(a)} Ours leads ImageReward at most NFE budgets and peaks near 500.
    \textbf{(b)} During post-training alignment, unoptimized ImageReward and PickScore improve and remain stable over 120 steps.}
    \label{fig:reward_analysis}
\end{figure}

\noindent\textbf{Test-Time Alignment Dynamics.}
Fig.~\ref{fig:reward_analysis}(a) compares RBF~\cite{kim2025inferencetimescalingflowmodels} under equal NFE budgets. As compute increases, Latent Critic improves out-of-domain ImageReward, outperforms pixel-space rewards across most budgets, and peaks near 500 NFE before marginal returns diminish. Thus, at matched compute, latent feedback provides a more useful exploration signal rather than benefiting from a larger budget or merely maximizing its own score.

\noindent\textbf{Robustness to High Noise Levels.}
Temporal awareness is essential for scoring intermediate diffusion states. On the HPSv3 test split~\cite{ma2025hpsv3widespectrumhumanpreference}, clean-image rewards degrade sharply as noise removes visual evidence: HPSv3 falls from 73.39\% to 51.44\%, and PickScore from 66.19\% to 49.80\% at $\sigma=0.8$, making them ineffective for early filtering. In contrast, Latent Critic remains near 71--72\% through $\sigma=0.6$ and retains 66.83\% at $\sigma=0.8$ (Tab.~\ref{tab:hpsv3_testsplit_acc}), providing reliable feedback throughout trajectory optimization. It also outperforms DiNa-LRM at all tested noise levels, albeit slightly at high noise.


\setcounter{table}{1}
\begin{table}[!t]
\centering
\begingroup
\fontsize{10}{11.4}\selectfont
\setlength{\tabcolsep}{1.15pt}
\renewcommand{\arraystretch}{1.12}
\begin{tabularx}{\columnwidth}{@{}l*{5}{>{\centering\arraybackslash}X}@{}}
\toprule
\multirow{2}{*}{\textbf{Reward model}} &
\multicolumn{5}{c}{\textbf{Accuracy (\%) at noise level $\sigma$}} \\
\cmidrule(lr){2-6}
& \textbf{0.0} & \textbf{0.2} & \textbf{0.4} & \textbf{0.6} &
\textbf{0.8} \\
\midrule
LRM         & 54.69 & 54.77 & 54.97 & 50.58 & 49.08 \\
ImgRwd      & 60.13 & 60.56 & 57.67 & 51.55 & 50.81 \\
PickScore   & 66.19 & 64.39 & 58.33 & 51.06 & 49.80 \\
Aesthetic   & 56.43 & 56.93 & 57.33 & 53.16 & 52.10 \\
HPSv3       & \BestCell{\textbf{73.39}} & 70.24 & 58.98 & 51.19 & 51.44 \\
DiNa-LRM    & 70.36 & \SecondCell{\underline{70.51}} &
\SecondCell{\underline{69.85}} & \SecondCell{\underline{69.02}} &
\SecondCell{\underline{66.78}} \\
\textbf{Latent Critic (Ours)} &
\SecondCell{\underline{71.82}} & \BestCell{\textbf{72.00}} &
\BestCell{\textbf{71.49}} & \BestCell{\textbf{71.28}} &
\BestCell{\textbf{66.83}} \\
\bottomrule
\end{tabularx}
\endgroup

\caption{\textbf{Preference accuracy under diffusion noise.}
HPSv3 test accuracy (\%) at $\sigma$; $\sigma{=}1.0$ is omitted.
Dark/light blue marks best/second-best.}
\label{tab:hpsv3_testsplit_acc}
\end{table}

\noindent\textbf{Computational Efficiency.}
Removing VAE decoding cuts DiffusionNFT training from 13.6 to 10.0 hours ($1.36\times$) and saves 7.5 GB/GPU. In BoN, latent ranking decodes only the winner, reducing Aesthetic/HPSv3 latency from 12.5/15.4 to 8.7 seconds without changing the output protocol (Tab.~\ref{tab:latentcritic_efficiency}).

\setcounter{table}{2}
\begin{table}[!t]
\centering
\small
\setlength{\tabcolsep}{2.3pt}
\renewcommand{\arraystretch}{1.13}
\begin{tabular*}{\columnwidth}{@{\extracolsep{\fill}}llccc@{}}
\toprule
\multirow{2}{*}{\textbf{Reward}} &
\multirow{2}{*}{\textbf{Metric}} &
\multicolumn{2}{c}{\textbf{Measured cost} $\downarrow$} &
\multirow{2}{*}{\textbf{Gain}} \\
\cmidrule(lr){3-4}
& & \textbf{Pixel RM} & \textbf{Latent Critic} & \\
\midrule
\rowcolor{GroupGray}
\multicolumn{5}{@{}l}{\textbf{Post-training Alignment \;|\; DiffusionNFT}} \\
HPSv3 & Train time (h) & 13.6 & \textbf{10.0} & \textbf{1.36$\times$} \\
HPSv3 & Dec. VRAM/GPU & {68 }GB & \textbf{{60.5} GB} &
\textbf{-7.5 GB} \\
\addlinespace[1pt]
\rowcolor{GroupGray}
\multicolumn{5}{@{}l}{\textbf{Test-time Alignment \;|\; Best-of-$N$}} \\
Aesthetic & Latency (s/img) & 12.5 & \textbf{8.7} & \textbf{1.44$\times$} \\
HPSv3    & Latency (s/img) & 15.4 & \textbf{8.7} & \textbf{1.77$\times$} \\
\bottomrule
\end{tabular*}
\caption{\textbf{Downstream efficiency.}
Latent Critic reduces training and selection cost under matched settings;
lower is better.}
\label{tab:latentcritic_efficiency}
\end{table}

\noindent\textbf{\rev{Reward Hacking Analysis.}}
\rev{During SD3.5M post-training alignment, two unoptimized out-of-domain metrics, ImageReward and PickScore, rise and remain stable through 120 steps (Fig.~\ref{fig:reward_analysis}(b)); we observe no reward hacking in this regime.}

\subsection{Ablation Studies}

\noindent\textbf{Visual Feature Extraction Layers.}
Layer 18 performs best overall (Tab.~\ref{tab:ablation_rl_layer}(a)), balancing alignment semantics and pixel detail. Layer 20 is slightly weaker, while layers 11+20 improve Aesthetic but reduce preference discrimination.

\noindent\textbf{Text Encoder Analysis.}
Removing CLIP-L/G/T5-XXL lowers accuracy from 0.7182 to 0.6944/0.6875/0.6509 (Tab.~\ref{tab:ablation_rl_layer}(b)). CLIP-L/G remain complementary despite a CKA value of 0.61; T5 is more distinct (0.24/0.21) and most important for complex prompts and typography~\cite{esser2024scalingrectifiedflowtransformers}. We therefore retain all three.

\noindent\textbf{\newadd{Effect of Preference-Pair Filtering.}}
On the untouched HPSv3 test split, we compare critics trained with and without pair filtering using clean and noise-averaged accuracy; full results are in the supplement.

\setcounter{table}{3}
\begin{table}[!t]
\centering
\begingroup
\small
\setlength{\tabcolsep}{1.35pt}
\renewcommand{\arraystretch}{1.10}
\begin{tabular*}{\columnwidth}{@{\extracolsep{\fill}}lrrrrr@{}}
\toprule
\rowcolor{TablePanel}
\multicolumn{6}{@{}l}{\textbf{(a) Visual feature depth}} \\
\textbf{Layer(s)} &
\textbf{Pick}$\uparrow$ &
\textbf{HPSv3}$\uparrow$ &
\textbf{Aes.}$\uparrow$ &
\textbf{ImgRwd}$\uparrow$ &
\textbf{Acc}$\uparrow$ \\
\midrule
18      & \tabbest{\LAYERaPick} & \tabbest{\LAYERaHPS} &
          \LAYERaAes & \tabbest{\LAYERaImg} & \tabbest{\LAYERaAcc} \\
20      & \tabsecond{\LAYERbPick} & \tabsecond{\LAYERbHPS} &
          \tabsecond{\LAYERbAes} & \LAYERbImg & \tabsecond{\LAYERbAcc} \\
11 + 20 & \LAYERcPick & \LAYERcHPS &
          \tabbest{\LAYERcAes} & \tabsecond{\LAYERcImg} & \LAYERcAcc \\
\midrule
\rowcolor{TablePanel}
\multicolumn{6}{@{}l}{\textbf{(b) Text-encoder analysis}} \\
\addlinespace[0.04em]
\multicolumn{3}{@{}l}{\textbf{Leave-one-out}} &
\multicolumn{3}{l@{}}{\textbf{Pairwise CKA}} \\
\cmidrule(lr){1-3}\cmidrule(lr){4-6}
\multicolumn{2}{@{}l}{\textbf{Setting}} &
\textbf{Acc}$\uparrow$ &
\multicolumn{2}{l}{\textbf{Encoder pair}} &
\textbf{CKA}$\uparrow$ \\
\multicolumn{2}{@{}l}{Full model} &
\tabbest{\ENCfullAcc} &
\multicolumn{2}{l}{Mean of pairs} &
\CKAmean \\
\multicolumn{2}{@{}l}{w/o CLIP-L} &
\tabsecond{\ENCnoLAcc} &
\multicolumn{2}{l}{CLIP-L / CLIP-G} &
\tabbest{\CKAlg} \\
\multicolumn{2}{@{}l}{w/o CLIP-G} &
\ENCnoGAcc &
\multicolumn{2}{l}{CLIP-L / T5-XXL} &
\tabsecond{\CKAlt} \\
\multicolumn{2}{@{}l}{w/o T5-XXL} &
\ENCnoTAcc &
\multicolumn{2}{l}{CLIP-G / T5-XXL} &
\CKAgt \\
\bottomrule
\end{tabular*}
\endgroup

\caption{Latent Critic representation ablations.
(a) Visual layers: downstream metrics and HPSv3 test accuracy (Acc).
(b) Text-encoder leave-one-out accuracy and pairwise linear CKA; Mean averages
three pairs. Up arrows mean larger values (for CKA, not better performance).
Bold/underline marks best/second-best; mean CKA is unranked.}
\label{tab:ablation_rl_layer}
\end{table}

\begin{figure}[!t]
    \centering
    \includegraphics[width=\columnwidth]{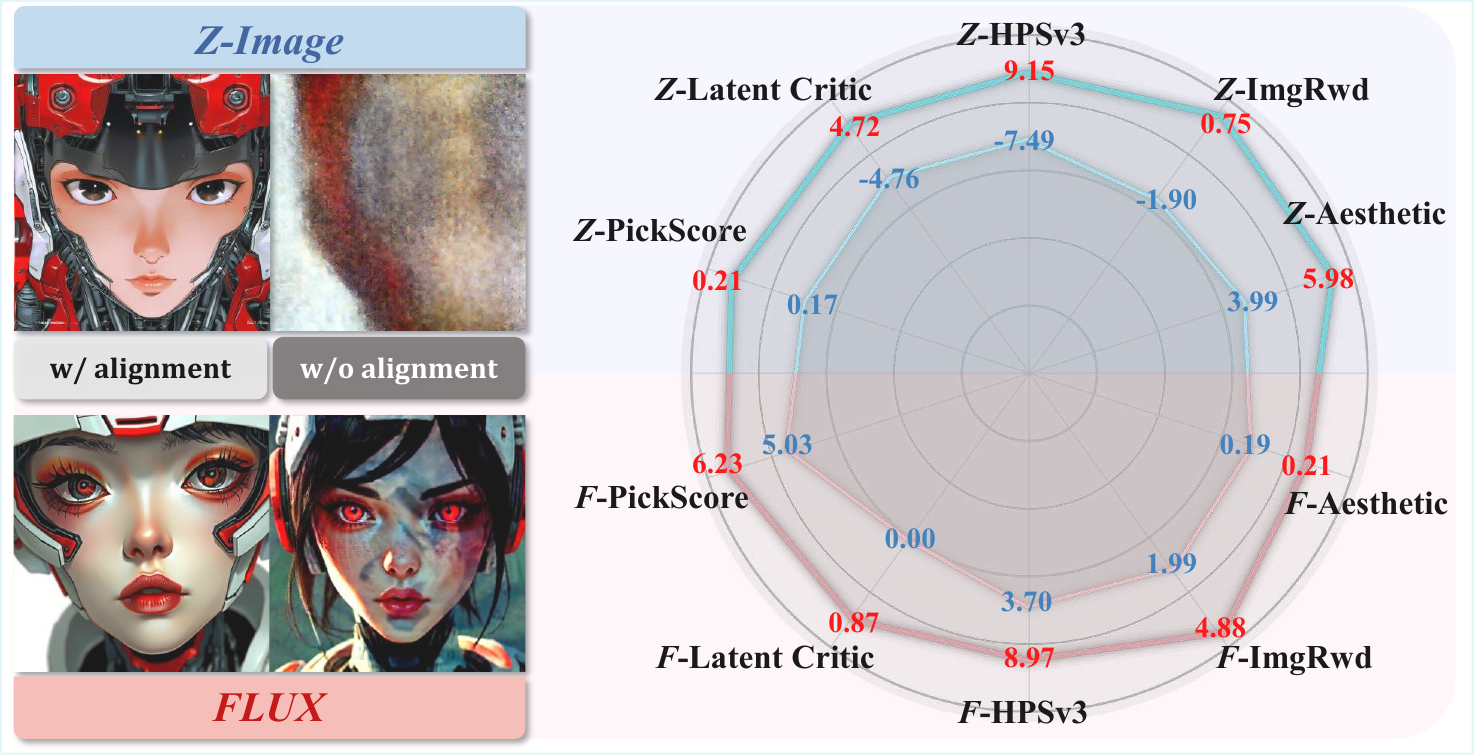}
    \caption{\textbf{Cross-model alignment on Z-Image (top) and FLUX (bottom).} Left: samples with/without alignment. Right: normalized metrics (\textbf{\textit{Z}-*}/\textbf{\textit{F}-*}); alignment improves most dimensions.}
    \label{fig:latent_alignment_case}
\end{figure}

\noindent\textbf{Cross-Model Latent Alignment.}
Direct SD3.5M-critic transfer to FLUX or Z-Image fails because their latent spaces differ. Latent Bridge restores quantitative and perceptual quality (Tab.~\ref{tab:rl_tts_results}; Fig.~\ref{fig:latent_alignment_case}), supporting canonicalization over model-specific retraining. FLUX-RBF ablations (Tab.~\ref{tab:latentbridge_component_ablation}) show that without reverse consistency, reconstruction fidelity drops most (Fréchet Inception Distance (FID)~\cite{heusel2017ganstrainedtimescaleupdate} 10.28$\rightarrow$13.54), along with downstream performance; FFT matching and EMA yield smaller, consistent gains. Thus, the objectives preserve preference semantics beyond low-level similarity. DiNa-LRM is close in-domain (0.7036 versus 0.7182 clean accuracy) but collapses on Z-Image transfer; Z-Image post-training and SDXL RBF further show reuse across flow and latent-diffusion families.

\setcounter{table}{4}

\begin{table}[!t]
\centering
\begingroup
\small
\setlength{\tabcolsep}{2.3pt}
\renewcommand{\arraystretch}{1.10}

\begin{tabularx}{\columnwidth}{@{}l*{4}{>{\centering\arraybackslash}X}@{}}
\toprule
\rowcolor{SectionShade}
\multicolumn{5}{@{}l}{\hspace{0.45em}\textbf{\textsc{Bridge fidelity}}} \\
\addlinespace[0.12em]
\textbf{Variant} &
\textbf{L1} \metricdown &
\textbf{PSNR} \metricup &
\textbf{SSIM} \metricup &
\textbf{FID} \metricdown \\
\midrule
\textbf{Full bridge} &
\textbf{\FullBridgeLOne} &
\textbf{\FullBridgePSNR} &
\textbf{\FullBridgeSSIM} &
\textbf{\FullBridgeFID} \\
w/o reverse &
\WithoutReverseLOneHeatCell &
\WithoutReversePSNRHeatCell &
\WithoutReverseSSIMHeatCell &
\WithoutReverseFIDHeatCell \\
w/o FFT &
\WithoutFFTLOneHeatCell &
\WithoutFFTPSNRHeatCell &
\WithoutFFTSSIMHeatCell &
\WithoutFFTFIDHeatCell \\
w/o EMA &
\WithoutEMALOneHeatCell &
\WithoutEMAPSNRHeatCell &
\WithoutEMASSIMHeatCell &
\WithoutEMAFIDHeatCell \\
\addlinespace[0.38em]
\rowcolor{SectionShade}
\multicolumn{5}{@{}l}{%
  \hspace{0.45em}\textbf{\textsc{Downstream utility (FLUX RBF)}}} \\
\addlinespace[0.12em]
\textbf{Variant} &
\textbf{Aes.} \metricup &
\textbf{HPSv3} \metricup &
\textbf{Pick} \metricup &
\textbf{ImgRwd} \metricup \\
\midrule
\textbf{Full bridge} &
\textbf{\FullBridgeAes} &
\textbf{\FullBridgeHPS} &
\textbf{\FullBridgePick} &
\textbf{\FullBridgeIReward} \\
w/o reverse &
\WithoutReverseAesHeatCell &
\WithoutReverseHPSHeatCell &
\WithoutReversePickHeatCell &
\WithoutReverseIRewardHeatCell \\
w/o FFT &
\WithoutFFTAesHeatCell &
\WithoutFFTHPSHeatCell &
\WithoutFFTPickHeatCell &
\WithoutFFTIRewardHeatCell \\
w/o EMA &
\WithoutEMAAesHeatCell &
\WithoutEMAHPSHeatCell &
\WithoutEMAPickHeatCell &
\WithoutEMAIRewardHeatCell \\
\bottomrule
\end{tabularx}

\endgroup

\caption{Latent Bridge ablation for FLUX-to-SD3.5 Medium transfer.
Coral marks degradation from Full bridge:
$<2$\% \heatkey{white}{unshaded},
2--$<8$\% \heatkey{HeatLight}{light},
8--$<20$\% \heatkey{HeatMedium}{medium}, and
$\geq20$\% \heatkey{HeatStrong}{dark}.
\metricdown/\metricup\ means lower/higher is better.}
\label{tab:latentbridge_component_ablation}
\end{table}

\noindent\textbf{Additional Ablations.}
Post-training duration and inference-time CFG ablations favor 90 epochs and CFG 2; full results are supplementary. Independent human and VLM evaluations also favor ours in general preference, visual appeal, and prompt alignment; protocols and results are supplementary.

 %
\section{Conclusion}
We present a latent-space framework for human-preference alignment. \textsc{Latent Critic} scores noisy states without pixel decoding, providing efficient, noise-aware rewards for post-training and test-time optimization. \textsc{Latent Bridge} canonicalizes heterogeneous VAE latents, enabling frozen-critic transfer without new preference annotations or retraining. Experiments on SD3.5M, FLUX, Z-Image, and SDXL validate alignment quality, efficiency, and cross-model reuse. This unifies flow and latent-diffusion alignment.


\clearpage
\graphicspath{{supplementary/}}

\renewcommand{\ttdefault}{qcr}

\definecolor{HeaderBG}{HTML}{F0EDF5}
\definecolor{GroupGray}{gray}{0.94}
\definecolor{BestCellBG}{HTML}{CFE2FF}
\definecolor{SecondCellBG}{HTML}{E8F1FF}
\definecolor{DeltaUpColor}{RGB}{255,83,73}
\definecolor{DeltaDownColor}{RGB}{0,149,182}
\definecolor{HeatVeryLight}{HTML}{FDF6F4}
\definecolor{HeatLight}{HTML}{FBEDEA}
\definecolor{HeatMedium}{HTML}{F4D2C9}
\definecolor{HeatStrong}{HTML}{E8AA9A}
\definecolor{NFEBlockA}{HTML}{F4F1F7}
\definecolor{NFEBlockB}{HTML}{EDF0F4}

\renewcommand{\DeltaUpTone}{DeltaUpColor}
\renewcommand{\DeltaDownTone}{DeltaDownColor}
\renewcommand{\DeltaUp}[1]{%
  \textcolor{\DeltaUpTone}{\textuparrow #1}}
\renewcommand{\DeltaDown}[1]{%
  \textcolor{\DeltaDownTone}{\textdownarrow #1}}

\renewcommand{\BestCell}[1]{%
  \cellcolor{BestCellBG}\textbf{#1}}
\renewcommand{\SecondCell}[1]{%
  \cellcolor{SecondCellBG}\underline{#1}}

\newcommand{\MetricValueTabEight}[2]{%
\mbox{#1%
  \if\relax\detokenize{#2}\relax
  \else
    \kern-0.1em%
    \raisebox{-0.6ex}{%
      \fontsize{5.0}{5.2}\selectfont #2}%
  \fi}%
}
\newcommand{\BestMetricCell}[2]{%
  \cellcolor{BestCellBG}\MetricValue{\textbf{#1}}{\DeltaUp{#2}}%
}
\newcommand{\SecondMetricCell}[2]{%
  \cellcolor{SecondCellBG}\MetricValue{\underline{#1}}{\DeltaUp{#2}}%
}

\newcommand{\SeamlessTopRule}{%
  \specialrule{\heavyrulewidth}{0pt}{0pt}%
}
\newcommand{\SeamlessHeaderRule}{%
  \specialrule{\lightrulewidth}{0pt}{\belowrulesep}%
}
\newcommand{\CoralVeryLightCell}[1]{\cellcolor{HeatVeryLight}#1}
\newcommand{\CoralLightCell}[1]{\cellcolor{HeatLight}#1}
\newcommand{\CoralMediumCell}[1]{\cellcolor{HeatMedium}#1}
\newcommand{\CoralStrongCell}[1]{\cellcolor{HeatStrong}#1}


\title{Supplementary Material for ``Reusable Latent Reward Interfaces for Diffusion Alignment''}
\author{Anonymous Submission}
\affiliations{}

\maketitle

\appendix
\section*{Appendix}

\section{Experimental Details}
\label{sec:appendix-exp-details}

In this section, we provide the training and evaluation details that are
omitted from the main paper due to space constraints. We first describe the
optimization setup for \emph{Latent Critic}, followed by the configuration
of the \emph{Latent Bridge} modules and the unified evaluation protocol
used across all experiments.

\noindent\textbf{Latent Critic Training.}
We initialize the Latent Critic from the publicly available Stable Diffusion
3.5 Medium (SD3.5M) checkpoint~\cite{esser2024scalingrectifiedflowtransformers},
and train it as a latent-space reward model by fine-tuning the DiT
feature extractor. The critic is supervised on a carefully
filtered subset of the Human Preference Dataset v3 (HPDv3)~\cite{ma2025hpsv3widespectrumhumanpreference},
containing $442{,}708$ text--image preference pairs. All images are resized
to a resolution of $512 \times 512$ and we do not apply additional data
augmentation so as to avoid introducing distributional shifts between the
training and evaluation pipelines.

For the text side, we instantiate $e_{\mathrm{L}}(c)$ and $e_{\mathrm{G}}(c)$
by reusing the CLIP-L and CLIP-G \emph{text\_embeds}, i.e., the pooled text
representations corresponding to the EOS token after the models' own projection
heads, without any additional sequence-level averaging or pre-normalization.
The T5-XXL branch $e_{\mathrm{T5}}(c)$ is obtained by taking the EOS-token
hidden state from the final encoder layer. We then concatenate the three
branches along the feature dimension, forming a $6{,}144$-dimensional vector
per prompt, and apply a single linear projection $\mathbb{R}^{6144}\!\to\!
\mathbb{R}^{d}$ to obtain the shared text embedding.
On the visual side, we extract conditional features from the SD3.5M
Transformer backbone at a fixed layer index $L$ corresponding to the
18th block (i.e., $\texttt{transformer\_blocks}[17]$ in a 24-layer stack),
and let $H_{L}(z_{\sigma},c,\sigma)$ denote the resulting hidden states.
The aggregator $\rho$ is implemented as a global average pooling over spatial
positions (realized via an adaptive $1\times 1$ pooling from a $64\times 64$
feature map), without additional $\ell_2$-normalization at this stage. Both
text and visual projections share a common embedding dimension $d=1{,}280$.

Optimization is performed using AdamW~\cite{loshchilov2019decoupledweightdecayregularization}
with a learning rate of $1 \times 10^{-5}$, weight decay of $0.3$, a linear
warmup over the first $1{,}000$ steps, and gradient clipping with a global
norm of $1.0$. Training is distributed across $8$ NVIDIA A800 GPUs using
BF16 mixed precision, DeepSpeed ZeRO Stage~2~\cite{aminabadi2022deepspeedinferenceenablingefficient,rajbhandari2020zeromemoryoptimizationstraining},
and data parallelism. Unless otherwise stated, we adopt a micro-batch size
of $2$ preference pairs per GPU with $2$ gradient accumulation steps, leading
to an effective global batch size of $32$ preference pairs.

Throughout training, the Flow Matching noise level $\sigma$~\cite{lipman2023flowmatchinggenerativemodeling}
is sampled uniformly from the discrete grid $\{0.00, 0.05, \dots, 0.95\}$ in
order to expose the critic to a broad range of diffusion timesteps. During
evaluation, we set $\sigma=0$ to align with the deterministic generation
setting used for downstream alignment. We further employ classifier-free
guidance (CFG) with a guidance scale of $7.0$~\cite{ho2022classifierfreediffusionguidance}
when forming the latent representations, while keeping the VAE decoder and
all three text encoders strictly frozen. With this configuration, training
the Latent Critic for $12{,}000$ optimization steps on $8$ A800 GPUs takes
approximately $8$ hours.

\noindent\textbf{\rev{Prompt Debiasing.}}
\rev{Following the preference objective in the main paper, we apply frequency debiasing while weighting all sampled noise levels equally.} Prompt weights are computed
as
$
w(c)
=
\frac{(n(c)+\tau)^{-1}}
{\mathbb{E}_{c'\sim\mathcal{D}}[(n(c')+\tau)^{-1}]},
$
with $n(c)$ denoting the corpus frequency of prompt $c$. We set the smoothing
constant to $\tau = 5$ in all experiments. \rev{There is no noise-dependent loss multiplier; each value sampled from the stated noise grid contributes with the same coefficient.} All remaining hyperparameters (gradient clipping, weight decay,
learning-rate warmup, and the noise grid for $p(\sigma)$) follow the defaults
specified above unless otherwise noted.

\noindent\textbf{Latent Bridge.}
To enable cross-model latent reward transfer, we train lightweight
\emph{Latent Bridge} modules that map the
latent spaces of FLUX and Z-Image into the canonical SD3.5M latent space.
The training corpus is constructed from a $540\mathrm{p}$ subset of the LSDIR
dataset, from which we sample roughly $85\mathrm{K}$ images. Each image is
center-cropped to $512 \times 512$ and further partitioned into non-overlapping
$256 \times 256$ patches. These patches are encoded with the corresponding
source and target VAEs, yielding a training set of approximately $340\mathrm{K}$
latent pairs.

Each Latent Bridge module consists of $12$ residual blocks with a hidden channel
dimension of $C_{\text{mid}} = 64$. We train these models using the AdamW
optimizer with a learning rate of $5 \times 10^{-4}$, $(\beta_1,\beta_2) =
(0.5, 0.95)$, and gradient clipping at a norm of $1.0$. The objective combines
three complementary terms: a Charbonnier reconstruction loss with weight
$\lambda_{\mathrm{rec}} = 1.0$, a frequency-domain FFT loss with weight
$\lambda_{\mathrm{spec}} = 0.1$, and a cycle-consistency loss with weight $\lambda_{\mathrm{cyc}}$.
For latent transformations that preserve dimensionality (e.g., SD1.x
$\leftrightarrow$ SDXL), we set $\lambda_{\mathrm{cyc}} = 1.4$; for cross-dimensional
mappings, we use a smaller value of $\lambda_{\mathrm{cyc}} = 0.1$ to avoid over-constraining
the projection.

Training schedules range from $20\mathrm{K}$ to $50\mathrm{K}$ steps depending
on the source--target architecture pair. For the $50\mathrm{K}$-step setting,
we adopt a cosine-annealing learning rate schedule that remains constant for
the first $35\mathrm{K}$ steps and then decays smoothly to $1 \times 10^{-8}$.
We employ FP16 mixed precision with GradScaler, as well as an Exponential
Moving Average (EMA) with decay factor $\alpha = 0.999$; only the EMA weights
are used for all downstream inferences. All Latent Bridge models are trained
on $1$ NVIDIA A800 GPU.

\noindent\textbf{Evaluation Protocol.}
We quantitatively assess the alignment quality of Latent Critic and the
latent-space mappings induced by Latent Bridge using four widely adopted,
reference-free image evaluation metrics: PickScore~\cite{kirstain2023pickapicopendatasetuser},
HPSv3~\cite{ma2025hpsv3widespectrumhumanpreference}, Aesthetic Score, and
ImgRwd~\cite{xu2023imagerewardlearningevaluatinghuman}. In addition, we report
the native Latent Critic Score, which directly measures the internal
consistency of the learned latent reward model.

Unless otherwise specified, all quantitative comparisons are conducted by
sampling text prompts from both the HPDv3 test split and standard public
benchmark suites, and running all baselines on the same set of prompts. For
experiments that involve heterogeneous base models, candidate latents from
FLUX and Z-Image are first mapped into the SD3.5M space via the corresponding
Latent Bridge before scoring. 

\section{Additional Experiments}

\subsection{\rev{Independent Evaluation Protocols and Limitations}}

\begin{figure}[!t]
    \centering
    \includegraphics[width=0.98\columnwidth]{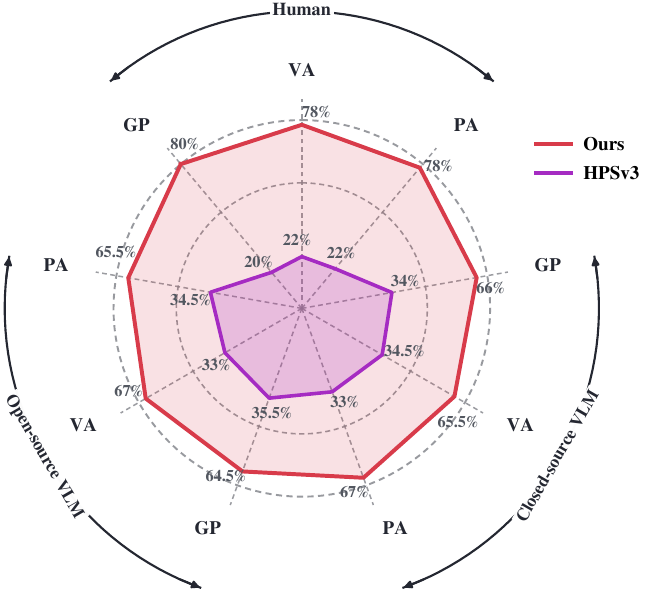}
    \caption{\textbf{Independent preference evaluation.} Pairwise human judgments use 9 annotators and 50 prompts; open- and closed-source VLM evaluations use 200 prompts. Ours is preferred across general preference, visual appeal, and prompt alignment.}
    \label{fig:human_vlm_eval}
\end{figure}

\noindent\textbf{Independent Human and VLM Evaluation.}
We conduct a 9-annotator human study on 50 prompts, comparing RBF(HPSv3) with post-training + test-time alignment (ours), and two pairwise VLM evaluations on 200 prompts, comparing RBF(HPSv3) with RBF(Ours). The open-source evaluator is Qwen3.6 and the closed-source evaluator is GPT-5.5. In Fig.~\ref{fig:human_vlm_eval}, GP, VA, and PA denote general preference, visual appeal, and prompt alignment, respectively. Our method is preferred across all three criteria by human annotators (80\%, 78\%, and 78\%), Qwen3.6 (64.5\%, 67\%, and 65.5\%), and GPT-5.5 (66\%, 65.5\%, and 67\%). These independent judgments complement the automatic metrics and avoid evaluating the method solely with its own critic.

\rev{The over-optimization analysis monitors ImageReward and PickScore, neither of which is optimized by the Latent Critic policy update. The observed curves remain stable through 120 steps. This is the training range used for the reported comparison, but it is shorter than the roughly 300-step regime in which reward hacking is often investigated; consequently, the experiment supports short-horizon stability rather than ruling out long-horizon exploitation.}

\begin{figure}[!t]
    \centering
    \includegraphics[width=\columnwidth]{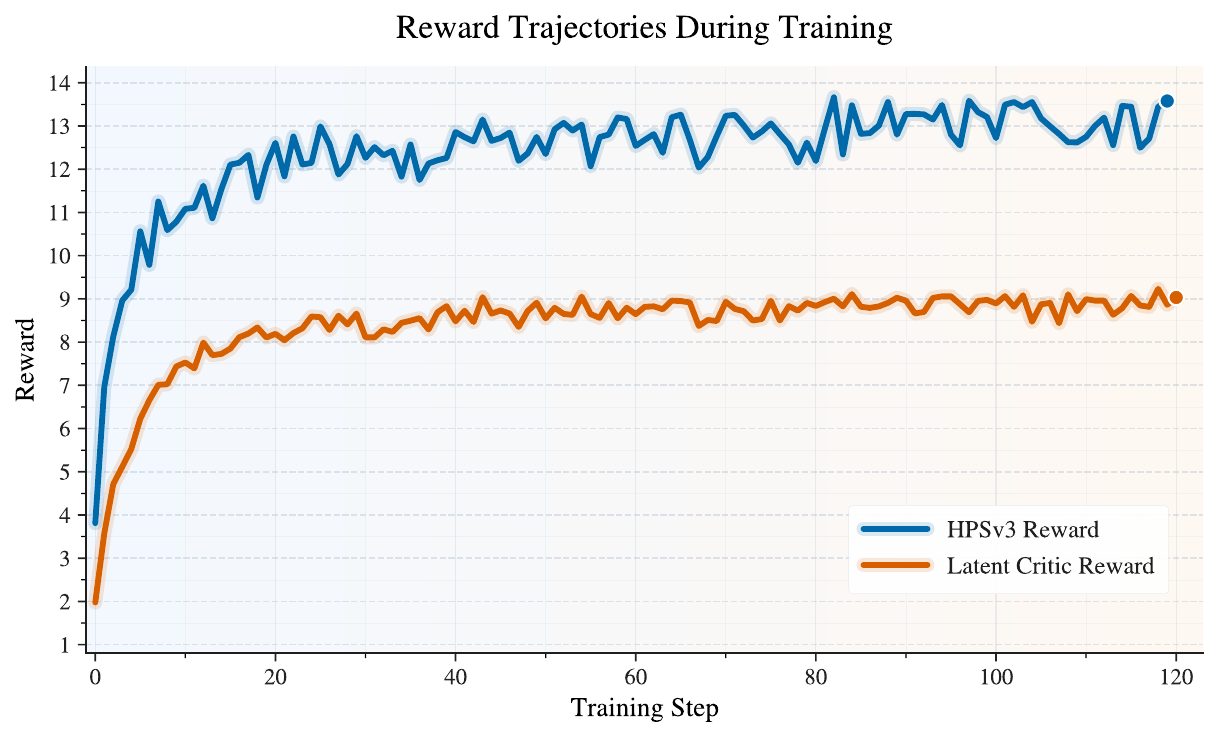}
    \caption{Reward trajectories during training. Both the HPSv3 reward and Latent Critic reward increase steadily; Latent Critic follows a smooth upward trend and remains aligned with the external HPSv3 signal.}
    \label{fig:reward_trajectory}
\end{figure}

\noindent\textbf{Stable Reward Optimization.}
Fig.~\ref{fig:reward_trajectory} visualizes the reward trajectories during DiffusionNFT~\cite{zheng2026diffusionnftonlinediffusionreinforcement} training. The Latent Critic exhibits lower variance and a smoother convergence curve than pixel-based HPSv3. By aligning directly with the target model's latent manifold, it bypasses error accumulation from nonlinear VAE reconstruction and supports stable policy learning.

\noindent\textbf{\rev{Trajectory Consistency and Low-SNR Semantics.}}
\rev{Preference labels are not assumed to be invariant along every denoising path. Filtering reduces unreliable pairs but does not guarantee that trajectories never intersect or reverse. Nevertheless, meaningful low-SNR comparison is supported empirically: Latent Critic remains above chance at $\sigma=0.8$, and RBF begins from low-SNR states yet improves ImageReward, which is sensitive to fine visual details. The small increase from 0.7182 at $\sigma=0$ to 0.7200 at $\sigma=0.2$ is within 0.18 percentage points and is consistent with the mild-noise activation effect also reported by concurrent latent-reward models; it should not be interpreted as monotonic improvement with noise.}

\noindent\textbf{\rev{Failure Modes.}}
\rev{The critic can favor reduced output diversity when post-training alignment is driven by a single reward and remains challenged by complex multi-object, color-binding, spatial-composition, and text-rendering prompts. Joint optimization with complementary rewards is a practical mitigation.}

\subsection{Additional Ablation Results}

\noindent\textbf{Post-training Alignment Configurations.}
We ablate two critical factors in the post-training alignment setting: training duration and inference-time CFG. As shown in Tab.~\ref{tab:rl_configuration_ablation}, 90 epochs provide the best balanced trade-off, saturating PickScore and HPSv3 without the slight ImageReward-oriented over-optimization observed at 120 epochs. Although the policy is trained without CFG, applying CFG 2 at inference mitigates the train--test distribution shift and gives the strongest overall quality. CFG 4 further increases alignment-oriented scores but substantially reduces aesthetic naturalness, confirming that moderate guidance is preferable.

\begin{table}[!t]
\centering
\begingroup
\fontsize{10}{11.4}\selectfont
\setlength{\tabcolsep}{0.15pt}
\renewcommand{\arraystretch}{1.13}
\begin{tabularx}{\columnwidth}{@{}>{\raggedright\arraybackslash}m{68pt}*{4}{Y}@{}}
\SeamlessTopRule
\rowcolor{HeaderBG}
\textbf{Configuration} &
\textbf{Pick}$\uparrow$ &
\textbf{HPSv3}$\uparrow$ &
\textbf{Aes.}$\uparrow$ &
\textbf{ImgRwd}$\uparrow$ \\
\SeamlessHeaderRule
\rowcolor{GroupGray}
\multicolumn{5}{@{}l}{\hspace{0.35em}\textbf{\textit{Training duration}}} \\
60 epochs          & \SecondCell{23.15} & 13.05 & \BestCell{6.26} & 1.25 \\
\textbf{90 epochs} & \BestCell{23.16} & \BestCell{13.21} &
                       \SecondCell{6.25} & \SecondCell{1.27} \\
120 epochs         & 23.14 & \SecondCell{13.19} & 6.23 & \BestCell{1.28} \\
\addlinespace[0.5pt]
\rowcolor{GroupGray}
\multicolumn{5}{@{}l}{\hspace{0.35em}\textbf{\textit{Inference-time CFG}}} \\
CFG$=0$           & 22.59 & 11.79 & \BestCell{6.68} & 0.95 \\
\textbf{CFG$=2$} & \BestCell{23.16} & \BestCell{13.21} &
                     \SecondCell{6.25} & \SecondCell{1.27} \\
CFG$=4$           & \SecondCell{23.11} & \SecondCell{13.20} &
                     6.00 & \BestCell{1.34} \\
\bottomrule
\end{tabularx}
\endgroup
\caption{\textbf{Ablation of post-training alignment configurations.}
Dark/light blue marks best/second-best within each configuration group.}
\label{tab:rl_configuration_ablation}
\end{table}

\noindent\textbf{Effect of Preference-Pair Filtering.}
We train otherwise identical critics with and without training-pair filtering and evaluate both on the complete, untouched HPSv3 test split; no test pair is filtered. Tab.~\ref{tab:preference_filtering_ablation} reports clean-state accuracy and accuracy averaged over noisy states to distinguish generalization from the filter's intended robustness to noise-induced preference reversal.

\begin{table}[!t]
\centering
\begingroup
\fontsize{10}{11.4}\selectfont
\setlength{\tabcolsep}{0.15pt}
\renewcommand{\arraystretch}{1.15}
\begin{tabularx}{\columnwidth}{@{}>{\raggedright\arraybackslash}m{116pt}*{2}{Y}@{}}
\toprule
\multirow{2}{*}{\textbf{Training-pair filtering}} &
\multicolumn{2}{c}{\textbf{Accuracy (\%)}} \\
\cmidrule(lr){2-3}
& \textbf{Clean}$\uparrow$ & \textbf{Noise-avg.}$\uparrow$ \\
\midrule
Without filtering & 69.78 & 68.66 \\
\textbf{With filtering (ours)} & 71.82 & 70.40 \\
\bottomrule
\end{tabularx}
\endgroup
\caption{\textbf{Effect of training-pair filtering} on the unfiltered HPSv3 test split.}
\label{tab:preference_filtering_ablation}
\end{table}

\subsection{Ablation of Latent Bridge}

\begin{figure}[!t]
    \centering
    \includegraphics[width=\columnwidth]{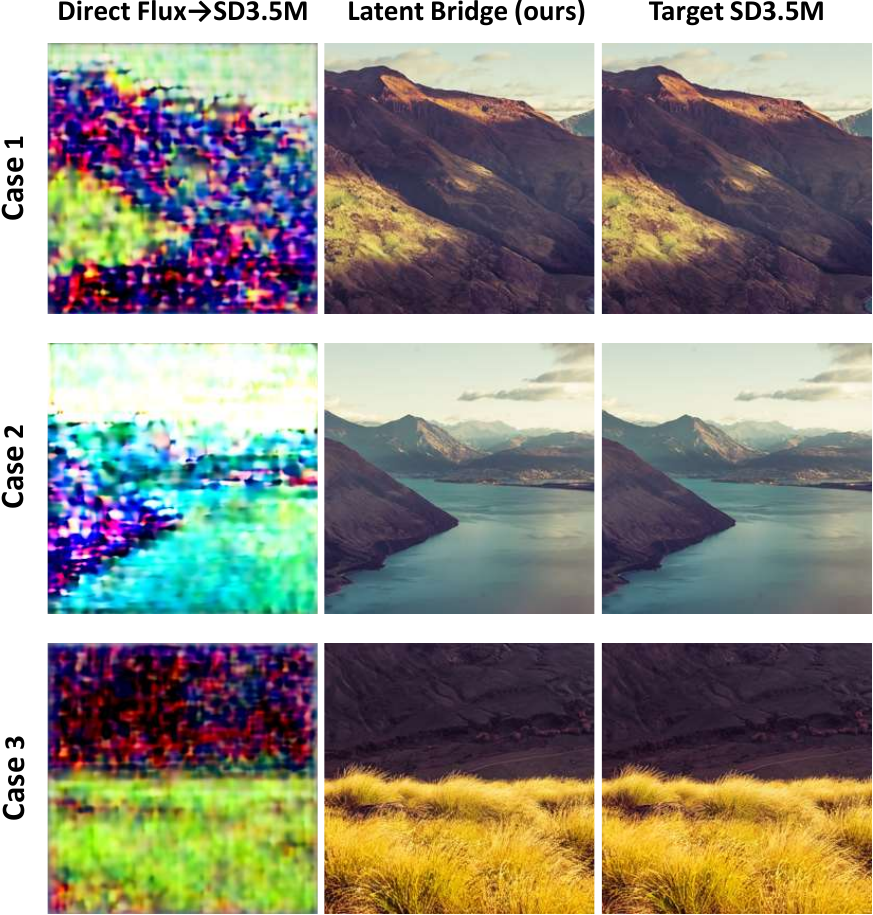}
    \caption{Qualitative ablation of \emph{Latent Bridge} on the
    FLUX$\rightarrow$SD3.5M setting. Each row (\emph{Case 1--3}) corresponds
    to a held-out sample, and each column to a decoding configuration:
    \textbf{left} -- direct decoding of FLUX latents with the SD3.5M VAE
    (ablation), \textbf{middle} -- reconstruction obtained via our Latent
    Bridge module, and \textbf{right} -- the SD3.5M target image. The
    Latent Bridge substantially improves structural consistency and visual
    fidelity.}
    \label{fig:bridge_ablation_cases}
\end{figure}

\paragraph{Qualitative analysis.}
Fig.~\ref{fig:bridge_ablation_cases} provides qualitative comparisons between
the baseline Latent Bridge and the direct-decoding ablation. Each row
corresponds to one held-out sample, and each column to a decoding
configuration: from left to right we show direct FLUX$\rightarrow$SD3.5M
decoding, our Latent Bridge module, and the SD3.5M target image. Without the
Latent Bridge, the decoded images exhibit strong artifacts, washed-out
textures, and pronounced geometric distortions; in many cases, the global
layout and object counts are no longer faithful to the target. By contrast,
Latent Bridge recovers sharp details and preserves both coarse structure and
fine-grained appearance, closely matching the SD3.5M outputs. These results
corroborate our quantitative findings and highlight that a learned
canonicalization layer is essential for reliable cross-model latent reward
transfer.

\paragraph{Preference consistency across noise levels.}
To assess the effect of \emph{Latent Bridge} on preference consistency, we
follow the evaluation setting and noise levels of Tab.~2 in the main paper.
Tab.~\ref{tab:bridge_noise_consistency} shows nearly identical results with
and without the bridge, with a maximum difference of only $0.07$ percentage
points.

\begin{table}[!t]
    \centering
    \begingroup
    \fontsize{10}{11.4}\selectfont
    \setlength{\tabcolsep}{2pt}
    \renewcommand{\arraystretch}{1.14}
    \begin{tabularx}{\columnwidth-8pt\relax}{@{}>{\raggedright\arraybackslash}m{94pt}@{\hspace{-45pt}}Y@{\hspace{16pt}}Y@{\hspace{16pt}}Y@{\hspace{16pt}}Y@{\hspace{16pt}}Y@{\hspace{15pt}}}
        \toprule
        \multicolumn{6}{@{}l}{\hspace{0.35em}\textbf{\textit{Preference consistency across noise levels}}} \\
        \textbf{Setting / $\sigma$} &
        \textbf{0.0} &
        \textbf{0.2} &
        \textbf{0.4} &
        \textbf{0.6} &
        \textbf{0.8} \\
        \midrule
        w/o Bridge & 71.82 & 72.00 & 71.49 & 71.28 & 66.83 \\
        w/ Bridge &
        \MetricValueTabEight{71.79}{\DeltaDown{0.03}} &
        \MetricValueTabEight{72.03}{\DeltaUp{0.03}} &
        \MetricValueTabEight{71.52}{\DeltaUp{0.03}} &
        \MetricValueTabEight{71.21}{\DeltaDown{0.07}} &
        \MetricValueTabEight{66.78}{\DeltaDown{0.05}} \\
        \bottomrule
    \end{tabularx}
    \endgroup
    \caption{\textbf{Preference consistency with and without Latent Bridge.}
    Preference consistency (\%) is measured using the same setting and noise
    levels as Tab.~2 in the main paper. Arrows indicate changes relative to
    w/o Latent Bridge.}
    \label{tab:bridge_noise_consistency}
\end{table}

\subsection{Effect of Evaluation Resolution on Latent Critic}

\begin{table}[t]
    \centering
    \begingroup
    \fontsize{10}{11.4}\selectfont
    \setlength{\tabcolsep}{0.15pt}
    \renewcommand{\arraystretch}{1.14}
    \begin{tabularx}{\columnwidth}{@{}*{4}{Y}@{}}
        \toprule
        \multicolumn{4}{@{}l}{\hspace{0.35em}\textbf{\textit{Latent Critic resolution sensitivity}}} \\
        \textbf{Noise $\boldsymbol{\sigma}$} &
        \textbf{Acc@$512$}$\uparrow$ &
        \textbf{Acc@$1024$}$\uparrow$ &
        \textbf{Gap}$\downarrow$ \\
        \midrule
        0.0 & \CoralVeryLightCell{0.7182} & \CoralMediumCell{0.6923} & \CoralStrongCell{0.0259} \\
        0.2 & \textbf{0.7200} & \CoralVeryLightCell{0.6945} & \CoralMediumCell{0.0255} \\
        0.4 & \CoralLightCell{0.7149} & \textbf{0.6965} & \CoralVeryLightCell{0.0184} \\
        0.6 & \CoralMediumCell{0.7128} & \CoralLightCell{0.6932} & \CoralLightCell{0.0196} \\
        0.8 & \CoralStrongCell{0.6683} & \CoralStrongCell{0.6571} & \textbf{0.0112} \\
        \bottomrule
    \end{tabularx}
    \endgroup
    \caption{\textbf{Resolution sensitivity of Latent Critic.}
    HPSv3 test accuracy for a critic trained at $512$ and evaluated at two
    resolutions. Gap is $\mathrm{Acc}_{512}-\mathrm{Acc}_{1024}$ at fixed
    $\sigma$. Coral depth encodes within-column degradation from the best
    (darker is worse); arrows determine the preferred direction. Best values
    are bold.}
    \label{tab:lrm_resolution_acc}
\end{table}

\begin{figure}[t]
    \centering
    \includegraphics[width=\linewidth]{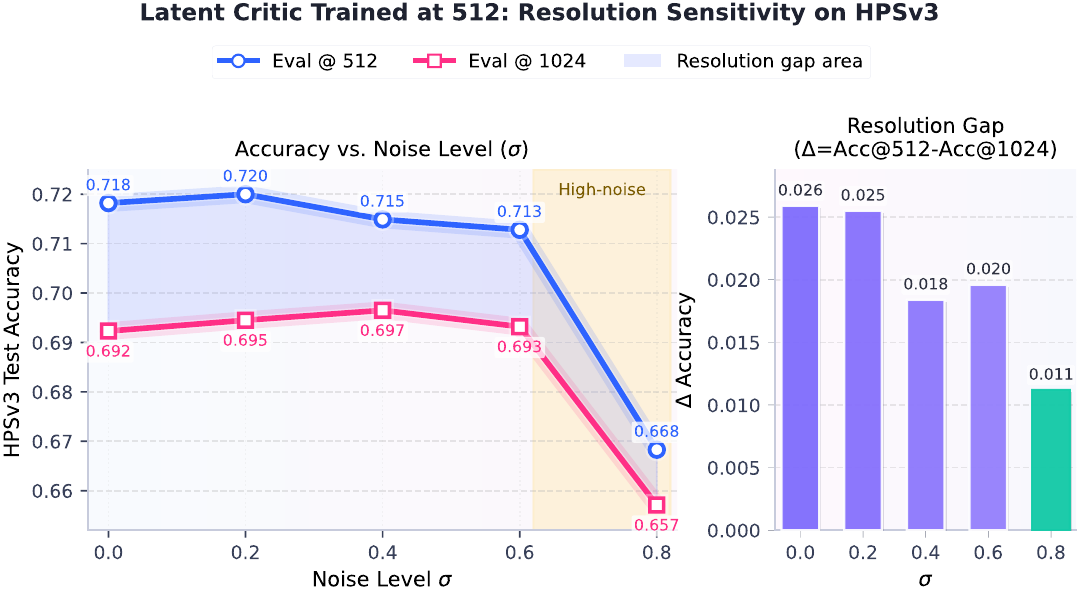}
    \caption{Resolution sensitivity of a Latent Critic trained at $512$ on the HPSv3
    test split. \textbf{Left:} accuracy trends across noise levels $\sigma$
    for evaluation at $512$ and $1024$, with the shaded region highlighting
    the high-noise regime. \textbf{Right:} per-$\sigma$ accuracy gap
    ($\mathrm{Acc}_{512}-\mathrm{Acc}_{1024}$), which decreases toward high
    noise and reaches its minimum at $\sigma=0.8$.}
    \label{fig:lrm_resolution_acc}
\end{figure}

\noindent
We further analyze how evaluation resolution affects the latent reward model
(Latent Critic) trained at $512\times512$. We keep the training setup unchanged
(i.e., training at $512$ resolution), and evaluate the same checkpoint on
the HPSv3 test split under two inference resolutions: $512$ and $1024$.
This setup follows common defaults in both DiffusionNFT-based post-training
alignment and test-time alignment pipelines, where $512$ is the standard operating
resolution.

\paragraph{Findings.}
Table~\ref{tab:lrm_resolution_acc} and Fig.~\ref{fig:lrm_resolution_acc}
show that evaluation at $512$ consistently outperforms evaluation at $1024$
for all tested noise levels, indicating a clear train--test resolution match
benefit. The absolute gap is largest at low-noise states ($\sigma\in\{0.0,0.2\}$)
and gradually shrinks as noise increases, with the smallest gap at
$\sigma=0.8$ (0.0112). Notably, both curves exhibit a marked drop at
$\sigma=0.8$, suggesting that under severe corruption the critic's preference
signal becomes less resolution-sensitive but also less discriminative overall.
These observations support our choice of $512$ as the default working
resolution in the main experiments, consistent with prevailing post-training and test-time alignment
evaluation protocols.

\subsection{Full Metric Dynamics Across NFE}

The main paper reports ImgRwd scaling curves versus NFE for RBF guidance.
Here we extend that analysis by reporting the full metric trajectory
(\emph{Aesthetic}, \emph{ImgRwd}, and \emph{HPSv3}) at NFE budgets
$\{100,300,500,1000\}$. Following the same protocol as the main text, we
compare three reward configurations under RBF:
\texttt{RBF(Aesthetic)}, \texttt{RBF(HPSv3)}, and
\texttt{RBF(Latent Critic)}.

\begin{table}[!t]
    \centering
    \begingroup
    \fontsize{10}{11.4}\selectfont
    \setlength{\tabcolsep}{0.15pt}
    \renewcommand{\arraystretch}{1.10}
    \begin{tabularx}{\columnwidth}{@{}>{\centering\arraybackslash}m{23pt}>{\raggedright\arraybackslash}m{65pt}*{3}{Y}@{}}
        \toprule
        \multicolumn{5}{@{}l}{\hspace{0.35em}\textbf{\textit{RBF guidance across NFE budgets}}} \\
        \textbf{NFE} &
        \textbf{Reward model} &
        \textbf{Aes.}$\uparrow$ &
        \textbf{ImgRwd}$\uparrow$ &
        \textbf{HPSv3}$\uparrow$ \\
        \midrule
        \cellcolor{NFEBlockA}
        & Aesthetic &
          \BestMetricCell{6.3433}{0.19} &
          \MetricValue{1.0419}{\DeltaUp{0.09}} &
          \MetricValue{9.2119}{\DeltaUp{0.22}} \\
        \cellcolor{NFEBlockA}
        & HPSv3 &
          \MetricValue{6.2202}{\DeltaUp{0.07}} &
          \SecondMetricCell{1.0798}{0.13} &
          \BestMetricCell{10.5020}{1.51} \\
        \cellcolor{NFEBlockA}\multirow{-3}{*}{\textbf{100}}
        & \textbf{Latent Critic} &
          \SecondMetricCell{6.2542}{0.10} &
          \BestMetricCell{1.1022}{0.15} &
          \SecondMetricCell{9.9606}{0.97} \\
        \midrule
        \cellcolor{NFEBlockB}
        & Aesthetic &
          \BestMetricCell{6.4085}{0.26} &
          \MetricValue{1.0838}{\DeltaUp{0.13}} &
          \MetricValue{9.3687}{\DeltaUp{0.38}} \\
        \cellcolor{NFEBlockB}
        & HPSv3 &
          \MetricValue{6.2046}{\DeltaUp{0.05}} &
          \SecondMetricCell{1.1148}{0.16} &
          \BestMetricCell{10.7433}{1.75} \\
        \cellcolor{NFEBlockB}\multirow{-3}{*}{\textbf{300}}
        & \textbf{Latent Critic} &
          \SecondMetricCell{6.2805}{0.13} &
          \BestMetricCell{1.1363}{0.19} &
          \SecondMetricCell{9.9824}{0.99} \\
        \midrule
        \cellcolor{NFEBlockA}
        & Aesthetic &
          \BestMetricCell{6.4138}{0.26} &
          \MetricValue{1.0675}{\DeltaUp{0.12}} &
          \MetricValue{9.2737}{\DeltaUp{0.28}} \\
        \cellcolor{NFEBlockA}
        & HPSv3 &
          \MetricValue{6.2189}{\DeltaUp{0.07}} &
          \SecondMetricCell{1.0818}{0.13} &
          \BestMetricCell{10.8099}{1.82} \\
        \cellcolor{NFEBlockA}\multirow{-3}{*}{\textbf{500}}
        & \textbf{Latent Critic} &
          \SecondMetricCell{6.2760}{0.13} &
          \BestMetricCell{1.2271}{0.28} &
          \SecondMetricCell{10.4592}{1.47} \\
        \midrule
        \cellcolor{NFEBlockB}
        & Aesthetic &
          \BestMetricCell{6.4496}{0.30} &
          \MetricValue{1.0399}{\DeltaUp{0.09}} &
          \MetricValue{9.2068}{\DeltaUp{0.22}} \\
        \cellcolor{NFEBlockB}
        & HPSv3 &
          \MetricValue{6.2314}{\DeltaUp{0.08}} &
          \SecondMetricCell{1.1420}{0.19} &
          \BestMetricCell{10.8333}{1.84} \\
        \cellcolor{NFEBlockB}\multirow{-3}{*}{\textbf{1000}}
        & \textbf{Latent Critic} &
          \SecondMetricCell{6.2664}{0.12} &
          \BestMetricCell{1.2115}{0.26} &
          \SecondMetricCell{10.2019}{1.21} \\
        \bottomrule
    \end{tabularx}
    \endgroup
    \caption{\textbf{Full metric dynamics across NFE budgets.}
    Results use RBF-based test-time alignment guidance. Red annotations give
    raw gains over the matched SD3.5M baseline (Aes. 6.15, ImgRwd 0.95,
    HPSv3 8.99); dark/light blue marks best/second-best within each NFE block.}
    \label{tab:nfe_full_metrics}
\end{table}

\paragraph{Analysis.}
Table~\ref{tab:nfe_full_metrics} reveals two consistent patterns.
First, each reward remains strongest on its own native target metric:
\texttt{RBF(Aesthetic)} is best on Aesthetic, and \texttt{RBF(HPSv3)} is best
on HPSv3 across all NFE budgets. Second, \texttt{RBF(Latent Critic)} shows
the strongest cross-metric scaling behavior on ImgRwd, achieving the best
ImgRwd at every NFE and peaking at NFE$=500$ (1.2271). This indicates that
Latent Critic benefits more from additional function evaluations before
saturation, i.e., it exposes stronger exploration headroom under RBF guidance.
Even when increasing NFE from 500 to 1000 yields diminishing returns,
Latent Critic remains the best ImgRwd performer, suggesting that latent-space
feedback provides a more effective exploration signal than pixel-space rewards
under the same compute budget.

\section{Latent Bridge Architecture}

In this section, we complement the training details above by describing the internal architecture of \emph{Latent Bridge} in more detail. The design goal is to obtain a
lightweight, fully convolutional module that can be instantiated for a wide
range of source--target model pairs while remaining numerically stable under
deep stacking and large spatial resolutions.

\paragraph{Overall structure.}
Each Latent Bridge adopts a three-stage head–core–tail architecture operating entirely in latent space. Given a source latent tensor
$z_{\mathrm{src}} \in \mathbb{R}^{C_{\mathrm{src}}\times H_{\mathrm{src}}\times
W_{\mathrm{src}}}$, the \emph{head} first lifts the channels into a shared
internal workspace with width $C_{\text{mid}}=64$; the \emph{core} then
applies a deep stack of residual blocks that implement the actual
canonicalization; finally, the \emph{tail} projects the transformed features
back to the target latent space dimensionality $C_{\mathrm{tgt}}$.
The entire network uses only $3\times3$ convolutions, GroupNorm, and SiLU
activations, and can therefore be evaluated efficiently on GPUs without
self-attention or large fully connected layers.

\paragraph{Head: dual-path channel expansion.}
The head receives $z_{\mathrm{src}}$ and maps it into a $64$-channel feature
volume $x_{0} \in \mathbb{R}^{64\times H_{\mathrm{mid}}\times W_{\mathrm{mid}}}$.
It contains two parallel convolutional paths: a \emph{shallow} path with a
single $3\times3$ convolution that performs a direct linear channel remapping,
and a \emph{deep} path formed by a stack of three $3\times3$ convolutions,
each followed by GroupNorm and SiLU, which provides additional nonlinearity
and local context aggregation. The outputs of the two paths are added and
passed through a final SiLU activation. This dual-path design preserves a
fast ``shortcut'' for information flow while still equipping the module with
sufficient capacity to resolve systematic mismatches between the source and
target VAEs.

\paragraph{Core: hierarchical residual transformation.}
The core is responsible for most of the representational change between
source and target latent spaces. To accommodate possible spatial-resolution
mismatches (e.g., when transferring between cascade models and SD-series
backbones), we first perform a nearest-neighbor resize so that
$H_{\mathrm{mid}}\times W_{\mathrm{mid}}$ matches the target latent resolution.
The resized feature map then traverses three consecutive \emph{residual
groups} (ResGroups). Each ResGroup contains four convolutional residual
blocks and is itself wrapped in a long skip connection around the group,
yielding a ``residual-in-residual'' hierarchy that keeps gradients well
conditioned even when stacking $12$ blocks in total.

Within each residual block, we apply GroupNorm and SiLU, followed by three
consecutive $3\times3$ convolutions (each again followed by SiLU) to refine
local structure. The block concludes with a simplified channel-attention
module: we first perform global average pooling over spatial dimensions to
obtain a per-channel descriptor, pass it through a single $1\times1$
convolution to produce channel-wise scaling factors, and then re-weight the
feature channels multiplicatively. Finally, the re-weighted activations are
added back to the block input. Compared to classical squeeze-and-excitation
designs, this simplified attention introduces minimal additional parameters
and latency while providing useful adaptivity to different latent statistics.
At the end of the core, a GroupNorm--SiLU pair is applied to stabilize the
output distribution before projection.

\paragraph{Tail: projection back to target space.}
The tail consists of a single $3\times3$ convolution that maps the
$64$-channel internal representation to the target latent dimensionality
$C_{\mathrm{tgt}}$ (e.g., $C_{\mathrm{tgt}}=16$ for SD3.5M).
The resulting tensor $\hat{z}_{\mathrm{tgt}} \in
\mathbb{R}^{C_{\mathrm{tgt}}\times H_{\mathrm{tgt}}\times W_{\mathrm{tgt}}}$
serves as the canonically aligned latent for downstream decoding or scoring.
In all experiments, a separate Latent Bridge is trained for each ordered
model pair (e.g., FLUX\,$\rightarrow$\,SD3.5M and Z-Image\,$\rightarrow$\,SD3.5M),
but the architecture and hyperparameters are shared.

\section{Additional Qualitative Results}

\subsection{Post-training Alignment with DiffusionNFT on DrawBench}

We first visualize the effect of replacing the hand-crafted reward in
DiffusionNFT-based post-training alignment with our Latent Critic on DrawBench prompts.
Starting from the SD3.5M backbone, we perform preference-based post-training alignment
under three reward choices: the native SD3.5M score, the HPSv3 metric, and
our Latent Critic. For each prompt, we generate samples after post-training alignment and
compare them side-by-side to inspect both aesthetic quality and semantic
faithfulness.

Qualitatively, we observe that Latent Critic consistently pushes the model
toward sharper, more cinematic renderings while preserving the core semantics
of the prompt. In text-heavy cases and structured scenes (e.g., traffic signs,
vehicles), Latent Critic reduces spurious artifacts and better respects
attributes such as color and spatial relations, indicating that the learned
latent reward captures both aesthetic and semantic cues.

\subsection{Test-time Alignment with Different Reward Models}

We next present qualitative results for the RBF-based test-time alignment
setup, where different reward models are used to guide sampling from FLUX
and Z-Image via Latent Bridge. For each base model, we compare three
guidance choices at fixed compute: Aesthetic, HPSv3, and Latent Critic.

Across both base models, Latent Critic not only enhances global style---with
richer lighting, contrast, and color harmony---but also strengthens semantic
grounding. For instance, it better respects the specified subject identity,
pose, and layout in character-centric cases, and produces more coherent
object interactions in multi-object scenes. These qualitative trends are
consistent with the quantitative gains reported in the main paper.

\begin{figure}[!t]
    \centering
    \includegraphics[width=\columnwidth]{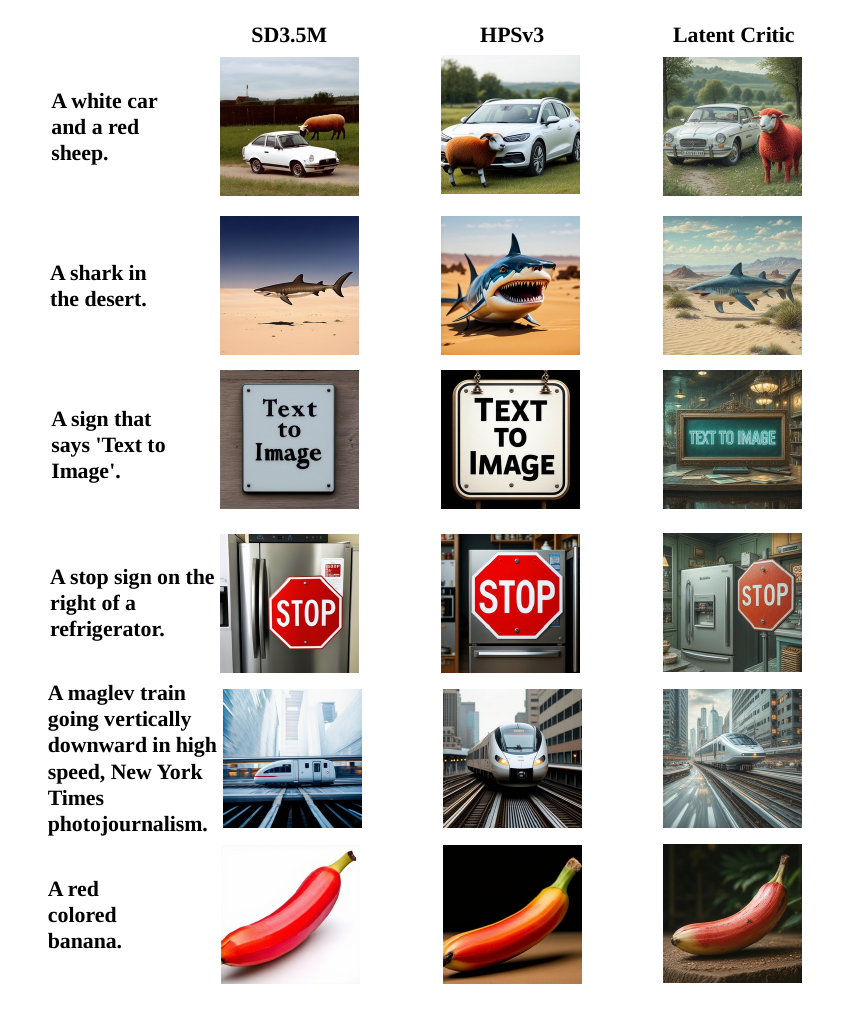}
    \caption{Qualitative post-training alignment results with DiffusionNFT on DrawBench under different reward models.}
    \label{fig:drawbench_rl}
\end{figure}

\FloatBarrier

\begin{figure*}[p]
    \centering
    \includegraphics[width=0.60\textwidth]{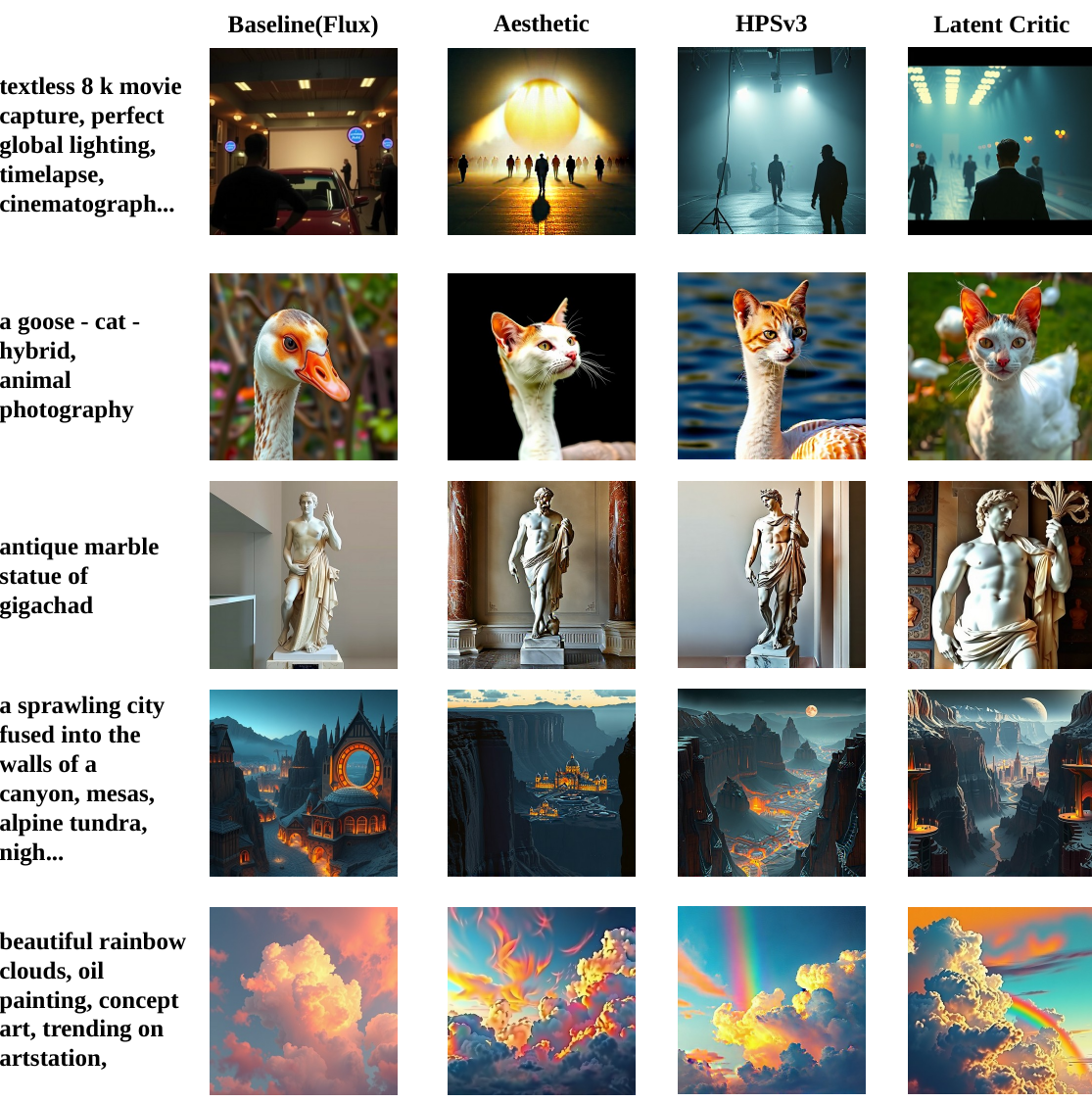}\par\vspace{0.7em}
    \includegraphics[width=0.60\textwidth]{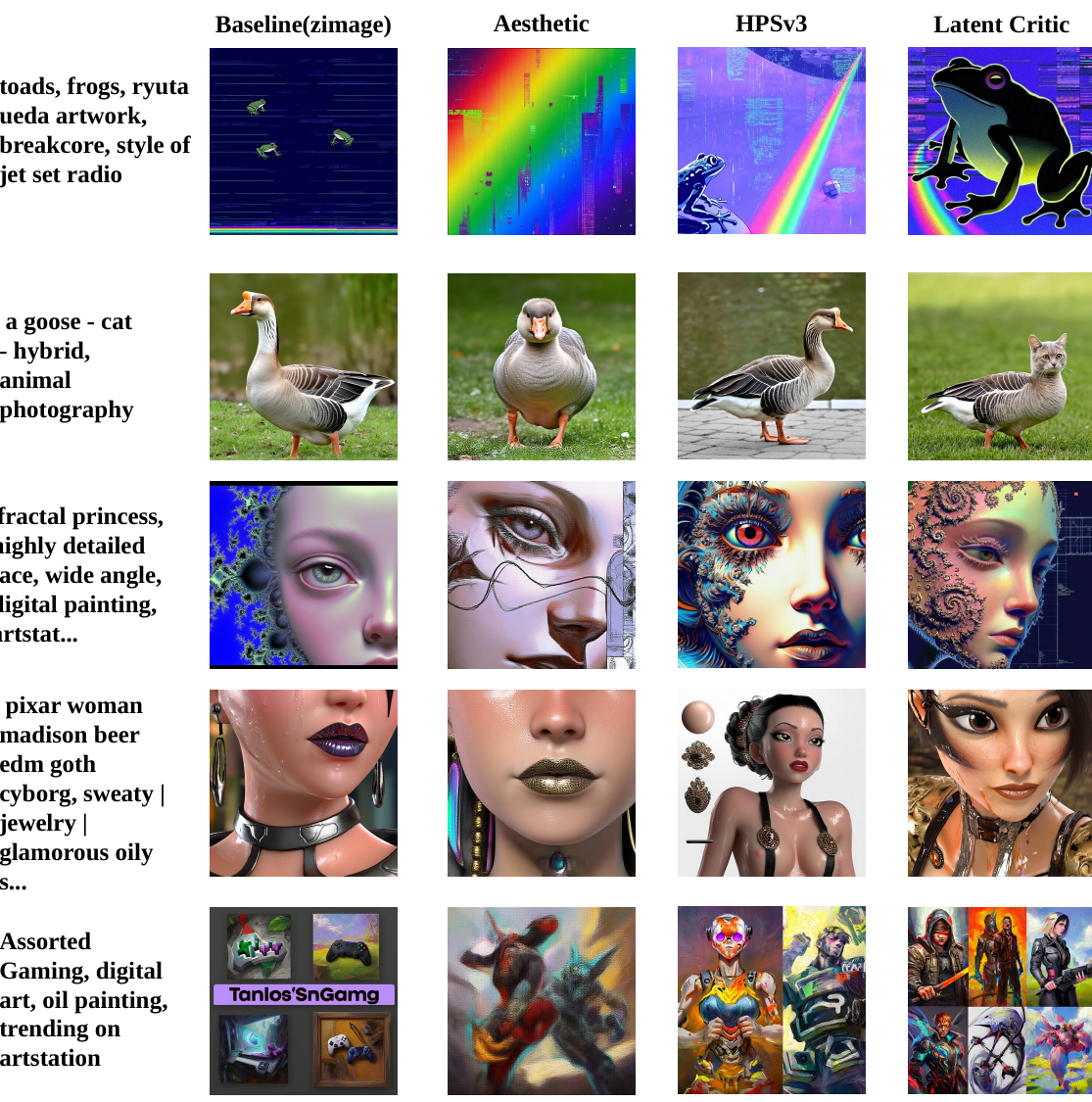}
    \caption{Qualitative test-time alignment results on \textbf{FLUX} (top) and \textbf{Z-Image} (bottom) under different reward models.}
    \label{fig:tts_cross_model}
\end{figure*}
 
\FloatBarrier
\end{document}